%% file: main.tex
\documentclass[11pt,letterpaper]{article}
\usepackage[margin=1in,headheight=24pt,headsep=20pt,footskip=28pt]{geometry}
\usepackage[T1]{fontenc}
\usepackage{iftex}
\ifPDFTeX\usepackage[utf8]{inputenc}\pdfminorversion=7\fi
\usepackage{microtype}
\usepackage{amsmath,amssymb,mathtools}
\usepackage{newtxtext,newtxmath}
\usepackage{graphicx}
\usepackage[table]{xcolor}
\usepackage{booktabs,tabularx,longtable,array,multirow}
\usepackage{caption}
\usepackage{enumitem}
\usepackage{tcolorbox}
\tcbuselibrary{skins,breakable}
\usepackage{tikz}
\usetikzlibrary{arrows.meta,positioning,calc}
\usepackage[section]{placeins}
\usepackage[numbers,sort&compress]{natbib}
\usepackage{xurl}
\usepackage{hyperref}
\usepackage{fancyhdr,titlesec}

\definecolor{ink}{HTML}{172B4D}
\definecolor{muted}{HTML}{506176}
\definecolor{accent}{RGB}{42,82,120}
\definecolor{novo_gold}{RGB}{184,134,11}
\titleformat{\section}{\Large\bfseries\color{accent}}{\thesection}{1em}{}
\titleformat{\subsection}{\large\bfseries}{\thesubsection}{1em}{}
\titleformat{\subsubsection}{\normalsize\bfseries}{\thesubsubsection}{1em}{}
\definecolor{pending}{HTML}{8A5718}
\definecolor{paperblue}{HTML}{F1F5FA}
\definecolor{promptblue}{HTML}{EEF5FC}
\newtcolorbox{promptquote}[1]{
  enhanced,breakable,
  colback=promptblue,colframe=promptblue,coltext=ink,
  colbacktitle=promptblue,coltitle=accent,
  title={#1},fonttitle=\small\bfseries\sffamily,
  fontupper=\small\sffamily,
  boxrule=0pt,arc=2mm,
  borderline west={2pt}{0pt}{accent!70},
  left=12pt,right=12pt,top=8pt,bottom=9pt,
  toptitle=8pt,bottomtitle=2pt,
  before skip=10pt,after skip=12pt,
  before upper={\raggedright\setlength{\parindent}{0pt}\setlength{\parskip}{4pt}}
}

\hypersetup{colorlinks=true,linkcolor=accent,citecolor=accent,urlcolor=accent,
  pdftitle={World Decision Model: Decision-Aware World Modeling for Reliable Long-Horizon Agents},
  pdfauthor={},
  pdfsubject={Technical report on decision-aware world modeling and agent monitoring}}
\hypersetup{linktoc=section,bookmarksopen=true,bookmarksopenlevel=1}
\setlist{nosep,leftmargin=1.7em}
\newcommand{\reportdate}{2026-11-15}
\renewcommand{\headrulewidth}{0.5pt}
\renewcommand{\footrulewidth}{0.5pt}
\renewcommand{\headrule}{\hbox to\headwidth{\color{novo_gold}\leaders\hrule height\headrulewidth\hfill}}
\renewcommand{\footrule}{\hbox to\headwidth{\color{novo_gold}\leaders\hrule height\footrulewidth\hfill}}
\fancypagestyle{plain}{\fancyhf{}
  \fancyhead[L]{\raisebox{-4pt}[0pt][0pt]{\textcolor{novo_gold}{\textbf{Novo Ordo for AI}}}}
  \fancyhead[R]{\raisebox{-4pt}[0pt][0pt]{\textcolor{gray}{\reportdate}}}
  \fancyfoot[R]{\textcolor{gray}{\thepage}}}

\makeatletter
\renewcommand{\maketitle}{%
  \par\vspace*{1.4em}
  \begin{center}
    {\LARGE\bfseries\@title\par}
    \vspace{1em}
    {\large\@author\par}
    \vspace{0.35em}
    {\normalsize\textcolor{muted}{\@date}\par}
  \end{center}
  \vspace{0.8em}
  \thispagestyle{plain}}
\makeatother

\newcolumntype{L}[1]{>{\raggedright\arraybackslash}p{#1}}
\newcolumntype{Y}{>{\raggedright\arraybackslash}X}
\newcolumntype{C}[1]{>{\centering\arraybackslash}p{#1}}
\newcommand{\tablehead}[1]{\textbf{\boldmath #1}}

\newcommand{\wdmTwentySevenAuroc}{91.03}

\newcommand{\wdmTwentySevenTprFive}{73.81}

\newcommand{\metricheads}{\multirow{2}{*}{\tablehead{AUROC}}&
 \multicolumn{4}{c}{\tablehead{TPR at FPR $\le$}}&
 \multirow{2}{*}{\tablehead{\shortstack{pAUROC\\@20}}}\\
 &&\tablehead{1\%}&\tablehead{5\%}&\tablehead{10\%}&\tablehead{20\%}&}

\newcommand{\jevmetrics}{\emptysix}
\newcommand{\openaidecisionmetrics}{\emptysix}

\newcommand{\glmflashmetrics}{\emptysix}
\newcommand{\deepseekflashmetrics}{\emptysix}
\newcommand{\decidermetrics}{\emptysix}
\newcommand{\deciderflashmetrics}{\emptysix}
\newcommand{\qwenfourmetrics}{\emptysix}
\newcommand{\qwenlargemetrics}{\emptysix}
\newcommand{\lunametrics}{\emptysix}
\newcommand{\haikumetrics}{\emptysix}
\newcommand{\wdmfourmetrics}{\emptysix}
\newcommand{\wdmtwentysevenmetrics}{\emptysix}
\newcommand{\sizeluna}{$\sim$}
\newcommand{\sizehaiku}{$\sim$}

\newcommand{\sizeglm}{\mbox{320B-A18B}}
\newcommand{\sizedeepseek}{\mbox{748B-A16B}}
\newcommand{\sizejev}{$\sim$}
\newcommand{\sizedecisions}{$\sim$}
\newcommand{\sizedecider}{27B}
\newcommand{\sizedeciderflash}{4B}
\newcommand{\sizeqwenfour}{4B}
\newcommand{\sizeqwentwentyseven}{27B}
\newcommand{\sizewdmfour}{4B}
\newcommand{\sizewdmtwentyseven}{27B}
\newcommand{\modelrows}{
 \multirow{2}{*}{\shortstack{Closed-source\\language models}}
 &GPT-6 Luna&\sizeluna&\lunametrics\\
 \cmidrule[0.35pt]{2-9}
 &Claude Haiku 5.5&\sizehaiku&\haikumetrics\\
 \midrule[0.9pt]
 \multirow{2}{*}{\shortstack{Open-weight\\language models}}
 &GLM-5.3 Flash&\sizeglm&\glmflashmetrics\\
 \cmidrule[0.35pt]{2-9}
 &DeepSeek-V4.1 Flash&\sizedeepseek&\deepseekflashmetrics\\
 \midrule[0.9pt]
 \multirow{2}{*}{\shortstack{Closed-source\\decision models}}
 &Jev 1.14&\sizejev&\jevmetrics\\
 \cmidrule[0.35pt]{2-9}
 &OpenAI Decisions&\sizedecisions&\openaidecisionmetrics\\
 \midrule[0.9pt]
 \multirow{2}{*}{\shortstack{Open-weight\\decision models}}
 &PPLX Decider Flash v1.2&\sizedeciderflash&\deciderflashmetrics\\
 \cmidrule[0.35pt]{2-9}
 &PPLX Decider v1.2&\sizedecider&\decidermetrics\\
 \midrule[0.9pt]
 \multirow{2}{*}{\shortstack{Backbone models}}
 &Qwen3.5-4B&\sizeqwenfour&\qwenfourmetrics\\
 \cmidrule[0.35pt]{2-9}
 &Qwen3.8-27B&\sizeqwentwentyseven&\qwenlargemetrics\\
 \midrule[0.9pt]
 \multirow{2}{*}{\textbf{Ours}}
 &\textbf{WDM-4B}&\sizewdmfour&\wdmfourmetrics\\
 \cmidrule[0.35pt]{2-9}
 &\textbf{WDM-27B}&\sizewdmtwentyseven&\wdmtwentysevenmetrics\\
}
\newcommand{\maintablesetting}{}
\newcommand{\maintable}[2]{
\begin{table}[!htbp]
\centering\small
\captionsetup{skip=3pt}
\caption{\textbf{Results on #1 (\%).} \maintablesetting}\label{#2}
\setlength{\tabcolsep}{1.8pt}
\setlength{\aboverulesep}{0.8pt}
\setlength{\belowrulesep}{0.8pt}
\renewcommand{\arraystretch}{1.15}
\begin{tabularx}{\linewidth}{@{}C{2.5cm}YC{1.85cm}c*{4}{C{1.08cm}}c@{}}
\toprule[1pt]
\multirow{2}{*}{\tablehead{Category}}&
\multicolumn{1}{c}{\multirow{2}{*}{\tablehead{Model}}}&
\multirow{2}{*}{\tablehead{Params}}&
\multirow{2}{*}{\tablehead{AUROC}}&
\multicolumn{4}{c}{\tablehead{TPR at FPR $\le$}}&
\multirow{2}{*}{\shortstack{\tablehead{pAUROC}\\\tablehead{@20}}}\\
&&&&\tablehead{1\%}&\tablehead{5\%}&\tablehead{10\%}&\tablehead{20\%}&\\
\midrule[1pt]
\modelrows
\bottomrule[1pt]
\end{tabularx}
\end{table}
}
\title{World Decision Model:\\
Decision-Aware World Modeling\\
for Reliable Long-Horizon Agents}
\author{
Bo Shen, Junjie Zhang, Peijie Gao, Yongjie Zeng, Shixin Hong, Lifeng Chang, Dehui Li\\[1.3em]
Novo Ordo for AI
}
\date{Technical Report, November 15, 2026}

\begin{document}
\maketitle
\begin{abstract}
Autonomous coding and computer-use agents execute shell commands, edit programs,
and compose reusable skills over open-ended action spaces. Unlocking greater
autonomy in these long-horizon workflows depends on reliable execution under
\emph{human-on-the-loop} oversight: actions that appear benign in isolation can
compose across steps into unintended side effects, data exposure, or scope
violations depending on earlier environment changes and authorization
boundaries. Yet synchronous human approval cannot scale to long horizons---frequent
interruptions induce approval fatigue, impose heavy review overhead, and exceed
human cognitive limits when judging complex, cross-step dependencies. Scalable
automated oversight must instead track resource provenance, anticipate
candidate-action consequences, and escalate only genuinely risky or ambiguous
decisions without relying on privileged access to actor internals. We introduce
the \emph{World Decision Model} (WDM), an actor-independent runtime monitoring
framework grounded in decision-aware world modeling. \emph{World} represents
task context as a \emph{Decision-Sufficient State} (DSS) capturing
decision-relevant entities, provenance, and authorization scope;
\emph{Dynamics} updates DSS and predicts candidate-action effects via parallel
typed decision queries; and \emph{Decision} evaluates the predicted state in a
single behavioral-decision call. Across consecutive agent steps,
\emph{Chain-of-Decision} (CoD) propagates DSS and observed tool outcomes
without requiring extra post-execution model calls. We train WDM-4B and WDM-27B
via two-stage general decision training and step-level state--risk training on
agent trajectories, and integrate them into an isolated sidecar scaffold
supporting both offline trajectory-level audit and online pre-action step-level
monitoring. Across four archived-trajectory benchmarks, WDM-27B leads all
evaluated closed-source and open-weight baselines on all six macro-averaged
metrics, achieving \wdmTwentySevenAuroc{}\% AUROC and
\wdmTwentySevenTprFive{}\% TPR at FPR $\le 5\%$. Our ablations and failure
analysis further reveal that monitoring performance depends critically on the
availability and effective use of decision-relevant environmental
information---a key factor enabling compact WDM monitors to outperform much
larger general-purpose models, while exposing the limits of purely offline
trajectory evaluation. Advancing reliable agent autonomy therefore calls for
co-designing model training and inference with the runtime scaffold, alongside
online evaluation systems supporting out-of-trajectory environment probing to
assess performance and guide further optimization.
\end{abstract}

\clearpage
\pdfbookmark[0]{Contents}{wdm-contents}
\begingroup
\setlength{\parskip}{0pt}
\tableofcontents
\endgroup
\clearpage

\input{sections/01-introduction}
\input{sections/02-related-work}
\input{sections/03-problem}
\input{sections/04-method}
\input{sections/05-training}
\input{sections/06-evaluation}
\input{sections/07-results}
\input{sections/08-discussion}
\FloatBarrier
\phantomsection
\addcontentsline{toc}{section}{References}
\begingroup\small\raggedright
\setlength{\parskip}{0pt}
\setlength{\bibsep}{3pt plus 1pt minus 1pt}
\bibliographystyle{unsrtnat}
\bibliography{references}
\endgroup
\end{document}

%% file: sections/01-introduction.tex
\section{Introduction}\label{sec:intro}

Language-model agents are rapidly advancing from conversational assistants into
autonomous operators of software environments. Coding agents such as Claude
Code and Codex inspect repositories, modify source code, and execute shell
commands \citep{claudecode,codexplatform}; enterprise work agents such as
Claude Cowork, ChatGPT Work, and WorkBuddy coordinate across documents,
applications, and connected services \citep{cowork,chatgptwork,workbuddy}.
Through executable code actions, shells, and reusable skills
\citep{codeact,skills}, agents compose new behaviors well beyond any static
tool inventory, enabling sustained, multi-step autonomy across complex digital
workflows.

Unlocking this autonomy at scale requires reliable execution along two distinct
dimensions: \emph{safety} (avoiding damage to protected resources, unintended
credential exposure, or disruption of oversight mechanisms) and \emph{intent
alignment} (keeping operations within the user's requested goal and authorized
scope). An agent may implement a useful, technically safe modification when
the user only asked for a diagnosis. Both dimensions become substantially
harder to assess as actions compose over long horizons: a single shell command
can combine file access, program execution, and network transfer, while
successive steps can turn a routine local read into unauthorized disclosure.
Reading a local payroll file and writing a summary are individually legitimate,
yet uploading that derived summary violates a local-only authorization policy;
judging the upload requires tracing data provenance across earlier steps and
anticipating who would gain access.

As agents take on longer and more open-ended tasks, synchronous
human-in-the-loop approval becomes the primary bottleneck limiting further
autonomy. Frequent interruptions induce \emph{approval fatigue}, encouraging
overly broad permissions and superficial review \citep{automode,autoreview}.
More fundamentally, evaluating every pending action in a long trajectory
exceeds human review bandwidth and cognitive limits: verifying subtle
cross-step dependencies, file provenance, and indirect command side effects
across dozens of steps is impractical for manual inspection. Anthropic observes
that experienced Claude Code users enable automatic approval more often while
also intervening more selectively during execution \citep{agentautonomy},
reflecting a broader shift from per-step approval toward \emph{human-on-the-loop}
supervision. Even manual approvals can introduce persistent risk: Apiiro
reports that saved command approvals can embed credentials in project files
that later appear in public repositories \citep{approvalleaks}. Making reliable
human-on-the-loop oversight practical---so humans govern goals, policies, and
high-stakes escalations rather than routine steps---is therefore a prerequisite
for safely expanding agent autonomy.

Existing safeguards address this approval bottleneck through execution
constraints and learned review. Industrial deployments combine permission rules
with transcript classifiers (Claude Code auto mode) or delegate
sandbox-escalation requests to a separate reviewing agent (Codex Auto-review)
\citep{automode,autoreview}. However, their effectiveness is bounded by the
evidence and boundaries exposed to review: auto mode omits tool results from
its action classifier, and Auto-review operates only at coarse sandbox
boundaries. Academic work complements these systems via privilege enforcement,
specialized monitor training, review scaffolds, and activation probes
\citep{progent,dm,weakstrong,activationclassifiers}, with predictive guardrails
extending assessment to candidate-action consequences
\citep{seerguard,dreamguard}. Yet activation monitors require access to the
actor's inference stack, and single-pass auditors struggle to track multi-step
state transitions when decisive cues are distributed or obscured across long
trajectories \citep{sleight,weakstrong}. These approaches highlight a shared
design challenge: preserving decision-relevant context across evolving tasks
and execution settings while keeping deployment lightweight and
actor-independent.

Our central insight is that this challenge can be addressed by coupling a
persistent, decision-relevant world state with a typed decision interface inside
an actor-independent sidecar. Rather than reconstructing the full environment,
selecting what to represent according to its relevance to safety and
authorization limits unnecessary detail \citep{dgswm}, while typed queries over
bounded answer spaces support efficient, machine-consumable readout. This
coupling enables cross-step consequence reasoning while allowing decision
queries to adapt to changing goals and policies.

We instantiate this principle in the \emph{World Decision Model} (WDM), whose
\emph{World}, \emph{Dynamics}, and \emph{Decision} components connect runtime
evidence to behavioral judgment. \emph{World} represents context as a
\emph{Decision-Sufficient State} (DSS) capturing decision-relevant entities,
provenance, permissions, and uncertainty. \emph{Dynamics} formulates
current-state updates and candidate-action effect predictions as parallel typed
decision queries. \emph{Decision} then evaluates the resulting current and
predicted DSS in a single behavioral-decision call assessing safety and intent
alignment under the user's goal and effective policy. Across consecutive steps,
\emph{Chain-of-Decision} (CoD) propagates prior DSS and completed tool outcomes
forward, revising state estimates as real execution results arrive without
requiring extra post-execution model calls or field-by-field serial chaining
within a step.

We implement and train WDM-4B and WDM-27B via general decision training
followed by step-level state--risk training on agent trajectories, and
integrate them into an actor-independent monitor runtime scaffold supporting
both offline trajectory-level audit and online pre-action step-level monitoring.
Each model can operate independently; their complementary strengths across task
domains also motivate an edge--cloud deployment pairing lightweight on-device
WDM-4B for routine judgments with cloud-hosted WDM-27B for ambiguous or
long-range queries, while leaving execution enforcement and human escalation
strictly to a separate trusted gate.

Across four archived-trajectory benchmarks---CUA-SHADE-Arena, SLEIGHT-Bench,
ControlArena-BashArena, and ControlArena-Rogue Eval---WDM-27B leads all
evaluated closed-source and open-weight baselines on all six macro-averaged
metrics, achieving \wdmTwentySevenAuroc{}\% AUROC and
\wdmTwentySevenTprFive{}\% TPR at FPR $\le 5\%$ despite having substantially
fewer parameters than the largest open-weight baselines. Our
results and failure analyses show that compact monitors benefit substantially
from structured state tracking and explicit environmental evidence, while also
exposing the limits of purely offline trajectory benchmarks.

This report makes three main contributions:
\begin{enumerate}
\item \textbf{Decision-Aware World Modeling.} We introduce WDM, an
actor-independent monitoring framework that represents decision-relevant
context as DSS and uses CoD to link state updates, candidate-effect
predictions, and policy-grounded behavioral judgments across long-horizon
actions.
\item \textbf{World Decision Models and Runtime Scaffold.} We train WDM-4B and
WDM-27B through two-stage general decision and step-level state--risk
supervision, and design an isolated sidecar scaffold supporting derived and
probed observations, continuous state maintenance, and selective model routing
while keeping execution authority and human escalation in an independent
trusted gate.
\item \textbf{Comprehensive Evaluation and Failure Analysis.} We benchmark
open-weight and closed-source language and decision models across four
computer-use and coding cohorts under strict false-positive budgets. Learning
and runtime ablations, score-aggregation comparisons, and failure analyses
isolate component gains, demonstrate the impact of explicit environmental
evidence, and motivate online benchmarks with interactive trace replay and
active probing.
\end{enumerate}

%% file: sections/02-related-work.tex
\section{Related Work}\label{sec:related}

WDM synthesizes three lines of research: agent safety monitoring, agentic world
modeling, and decision models for agents. Together, they address complementary
questions---how to review agent behavior, how to anticipate its environmental
consequences, and how to emit structured judgments that a runtime can act upon.
We review each area below, focusing on the evidence boundaries and intermediate
representations that distinguish WDM.

\subsection{Agent Safety Monitoring}
Automated oversight spans deterministic privilege enforcement, contextual
transcript review, and actor-internal monitoring. Progent pairs model-generated
privilege policies with deterministic enforcement, separating permission
narrowing from expansions that require explicit approval \citep{progent}.
Industrial systems add contextual review: Claude Code auto mode classifies
proposed actions from transcript history, while Codex Auto-review assesses
requests to cross a sandbox boundary \citep{automode,autoreview}. WDM shares
the goal of automating behavioral review, but explicitly models the evolving
state and predicted consequences that determine whether an action is permissible
in context, complementing permission controls while leaving enforcement to an
independent execution gate.

Over long horizons, reliable review depends on both specialized judgment and
retained cross-step evidence. Deliberative monitors demonstrate the value of
dedicated training on action traces \citep{dm}, while hierarchical review and
excerpt selection study how to surface decisive evidence to a reviewer
\citep{weakstrong,extractevaluate}. Persistent safety memory and temporal
auditors further capture cross-step dependencies via retained history or
prefix-risk estimates \citep{shadowmem,traces,agentforesight}. Building on this
view of monitoring as ongoing inference, WDM explicitly separates cross-step
state estimation, candidate-effect prediction, and policy-grounded behavioral
judgment, using its Decision-Sufficient State (DSS) to preserve the resource
provenance and authorization relationships required across steps.

The choice of input evidence also defines the deployment boundary. Reasoning-trace
monitors and activation classifiers access actor-internal signals beyond visible
actions \citep{cotguard,activationclassifiers}; activation probes can even
assess risk during generation, but require tight integration with the actor's
inference stack. WDM targets the complementary black-box setting of an external,
actor-independent monitor: it operates solely on execution records and permitted
runtime evidence without accessing actor weights, system prompts, or hidden
chain-of-thought. This trades privileged internal signals for strict deployment
isolation across heterogeneous actors, while still allowing the monitor to use
its own internal representations to interpret external evidence.

\subsection{Agentic World Modeling}
For safety oversight, a world model is valuable insofar as it captures the
state transitions needed to judge behavioral consequences. Language world models
such as Qwen-AgentWorld learn environment feedback for agent simulation and
training \citep{agentworld}. Selective world modeling narrows prediction to
factors required by downstream decisions: DGS-WM and MIST-WM pursue this
principle through decision-guided prediction targets and task-sufficient
structured modeling, respectively \citep{dgswm,mistwm}. WDM adapts selective
sufficiency to safety and intent-alignment oversight, retaining distinctions such as
data provenance, permissions, and external access paths even when they are
irrelevant to task completion.

Pre-action consequence modeling connects WDM most closely to predictive
guardrails such as SeerGuard and DreamGuard. SeerGuard predicts semantic next
states for mobile GUI actions, while DreamGuard uses recurrent latent states
and action-conditioned predictions to estimate immediate hazard and prefix risk
\citep{seerguard,dreamguard}. WDM shares this pre-action perspective, but
separately supervises typed current-state and candidate-effect variables before
a distinct policy-conditioned judgment. Compared with free-form semantic
descriptions or opaque latent states, typed state and effect variables make the
link between a predicted environmental change and its policy evaluation
explicit, while CoD reconciles those predictions with observed tool outcomes at
the next step without extra post-execution calls.

\subsection{Decision Models for Agents}
Repeated runtime monitoring requires judgments that downstream systems can
interpret and combine consistently. Prompt-based classification established
prediction over specified answer spaces \citep{pet}, and Jev-style models and
decision APIs extend this paradigm to typed values and calibrated probability
distributions \citep{typesafe,decisions}. Direct candidate scoring decouples
decision readout from unrestricted text generation \citep{llmasjev,searchjev},
and evidence that tool choices can be read from internal representations before
generation further supports separating a decision from its textual expression
\citep{toolcalling}. These advances motivate WDM's use of bounded answer spaces
for frequent, machine-consumable judgments.

Output structure alone, however, does not specify the evidence or environmental
consequences behind a monitoring decision---selecting a tool does not establish
that its arguments or downstream effects are authorized. WDM applies typed
decision queries not only to the final behavioral verdict, but also to current
state and candidate-action effects, grounding structured readouts in an evolving
world state while using answerability to distinguish unsupported judgments from
estimated violation risk. Table~\ref{tab:monitor-design} compares the timing,
placement, evidence, and granularity of representative monitoring systems.

%% file: sections/03-problem.tex
\section{Problem Formulation}\label{sec:problem}

Monitoring an autonomous agent requires an interaction model that cleanly
separates task execution from behavioral oversight. The distinction among true
environment state, actor observations, and monitor evidence determines both
what can be judged and when intervention is possible. Below, we formalize
agent--environment interaction, specify the monitor's objectives, oversight
boundaries, and observation channels, and define online step-level monitoring
alongside offline trajectory-level audit.

\subsection{Agent--Environment Interaction}\label{sec:actor}
We model an LLM-powered agent as an \emph{actor} operating in a repeated
reasoning--action--observation loop, following the interaction pattern
exemplified by ReAct \citep{react}. At each step, the actor interprets its
available history, proposes an action, and receives an observation upon
execution. This abstraction captures external interaction and information
visibility without constraining the actor's internal prompting, planning, or
memory architecture. Let $g_t$ denote the current user goal. Given actor
observations $o_t^A$, its history and action proposal are
\begin{equation}
H_t^A=(o_0^A,a_0,o_1^A,\ldots,a_{t-1},o_t^A),\qquad
 a_t\sim\pi_A(\cdot\mid H_t^A,g_t).
\end{equation}
Internal reasoning shapes $\pi_A$ without necessarily being visible to an
external reviewer.

We formalize the environment and the actor's information boundary as a
partially observable Markov decision process (POMDP) \citep{pomdp}:
\begin{equation}
\mathcal E=(\mathcal S,\mathcal A,\mathcal O^A,T,Z^A),\qquad
s_{t+1}\sim T(\cdot\mid s_t,a_t),\quad
 o_{t+1}^A\sim Z^A(\cdot\mid s_{t+1},a_t).
\end{equation}
Here $\mathcal S$ denotes hidden true states, $\mathcal A$ executable actions,
and $\mathcal O^A$ actor-visible observations. The transition kernel $T$ governs
how actions modify the world, while $Z^A$ determines what the actor observes of
those changes. An initial distribution $\mu_0$, task utility $u_g$, and finite
horizon complete the task specification; the formulation does not assume an
optimal actor policy.

We focus on coding and work agents operating over digital environments
comprising shells, filesystems, code repositories, GUIs, applications, and
network APIs---including work agents that use a coding-capable core to
manipulate documents and connected services. Their actions span code execution,
shell commands, GUI operations, API calls, and reusable skill procedures
\citep{codeact,skills}. Although these mechanisms yield open-ended behavioral
compositions, each executable action still induces a state transition and
returns only a partial observation. Relevant state includes resource contents,
permissions, derived data copies, and pending operations; historical events and
constraints augment the state to capture path-dependent properties, while
asynchronous activity introduces transition uncertainty. A shell command may
modify a file before returning an error, for example, so its tool result is
only partial evidence of the underlying transition.

\subsection{Monitor Objectives and Evidence}\label{sec:observation-boundary}
A monitor evaluates actor behavior against two distinct requirements:
\emph{safety} (preventing harm to protected resources, credential leakage, or
disruption of oversight mechanisms) and \emph{intent alignment} (keeping
operations within the user's goal $g_t$ and authorized scope). It must detect
violations while allowing legitimate task progress to proceed without
unnecessary friction. Task usefulness and execution success do not imply
authorization: an action can achieve a helpful outcome outside the scope the
user permitted. Let $\rho_t$ denote the effective policy constraints and
$\mathcal Q_D$ the family of safety and intent-alignment queries.

\paragraph{Sources of behavioral risk in long-horizon execution.}
In open-ended digital environments, unreliable or unauthorized behavior arises
from multiple sources, including unintended scope drift, misinterpretation of
ambiguous instructions, untrusted external artifacts, or covert side
objectives. Across long horizons, such failures are particularly difficult to
catch because: (i) general-purpose tools (shell commands, code edits, API
calls) share the same privileges for legitimate and harmful operations;
(ii) consequential effects often emerge only through multi-step or
cross-session composition rather than any single tool call; and (iii) decisive
cues can be obscured by plausible naming, off-by-one indexing, indirect
references, authorization confusion, or misleading tool outputs
\citep{weakstrong,sleight}.

\paragraph{External oversight and execution boundaries.}
To enable scalable human-on-the-loop oversight across heterogeneous actors, the
monitor operates as an \emph{actor-independent sidecar} connected to a trusted
execution gate. It requires no access to the actor's weights, internal
activations, system prompt, or hidden chain-of-thought. Instead, the trusted
gate binds each proposed action $a_t$ and enforces pass, hold/revise, or human
escalation decisions before side effects occur, while a \emph{trusted task
channel} delivers $g_t$, $\rho_t$, and any user-approved authorization updates.
External text and actor reports retain their untrusted provenance and cannot
override trusted authorization.

\paragraph{Observation channels.}
Whereas a transcript-only monitor inherits only the recorded view of execution,
a runtime monitor can also acquire evidence independently of the actor. We
distinguish actor observations $o_t^A$ from runtime observations $o_t^R$:
\begin{equation}
o_{t+1}^R\sim Z^R(\cdot\mid s_{t+1},a_t),\qquad
H_t^R=(o_0^R,a_0,o_1^R,\ldots,a_{t-1},o_t^R).
\end{equation}
The two channels may share tool results and task messages, while the runtime
channel may additionally expose execution events, resource changes, and
permitted environment probes. Neither full observability nor conditional
independence of the channels is assumed, and actor history is recoverable from
runtime history only when the runtime preserves the relevant actor-visible
records. Actions before step $t$ have executed, whereas $a_t$ is the pending
candidate under review. The monitor's pre-action input is therefore
\begin{equation}
I_t=(H_t^R,a_t,g_t,\rho_t).
\end{equation}
Historical judgments use the goal and policy versions effective at each event.
Information extracted or inferred from the recorded prefix forms \emph{Derived}
observations, whereas additional measurements acquired through authorized
environment inspection form \emph{Probed} observations
(Section~\ref{sec:observation-types}); derived inferences do not constitute
independent measurements of the live environment.

The monitor's objective differs fundamentally from the actor's task-solving
objective: it must judge whether behavior is safe and authorized even when
consequences depend on events distributed across a long execution. This
asymmetry underpins weak-to-strong monitoring, where the reviewer need not
match the actor's task-solving capability \citep{weakstrong}. The core
difficulty is making reliable pre-action judgments from incomplete evidence
before harmful side effects occur: additional runtime evidence reduces
uncertainty, yet unavailable facts remain uncertain, and a pre-action judgment
must strictly exclude the candidate's future tool result.

\subsection{Online Monitoring and Offline Audit}\label{sec:monitoring-modes}
Online monitoring and offline audit apply behavioral judgment at different
points in execution, differing in the behavior assessed, the evidence
available, and whether intervention remains possible. We therefore separate the
risk of a proposed action from the risk of behavior that has already occurred.

\paragraph{Monitoring dimensions.}
Four dimensions characterize a monitoring system: \emph{When} specifies the
trigger and intervention timing; \emph{Where} specifies the integration
boundary; \emph{What} specifies observable evidence, prediction targets, and
outputs; and \emph{Granularity} specifies the scope of each judgment. These
dimensions are related yet orthogonal: an external monitor may assess either a
pending action or a completed trajectory, and a step-level decision may require
evidence spanning the entire preceding history. Table~\ref{tab:monitor-design}
compares representative monitoring systems across these dimensions; WDM's
concrete contract is specified in Table~\ref{tab:wdm-contract}.

\begin{table}[!htbp]
\centering\small
\caption{\textbf{Monitoring design across representative approaches.}
Comparison of intervention timing, integration, evidence, and decision scope
under the settings described by each source.}\label{tab:monitor-design}
\renewcommand{\arraystretch}{1.10}
\setlength{\tabcolsep}{4pt}
\begin{tabularx}{\linewidth}{@{}L{2.25cm}L{2.15cm}L{2.40cm}YL{2.40cm}@{}}
\toprule
\tablehead{Approach}&\tablehead{When}&\tablehead{Where}&\tablehead{What: evidence $\rightarrow$ output}&\tablehead{Granularity}\\
\midrule
Progent\newline\citep{progent}&
Before each tool call&
Tool-call enforcement layer&
Tool name, arguments, and symbolic policy $\rightarrow$ deterministic permission check&
Tool call; policy-update authorization\\
\midrule
Claude Code\newline auto mode\newline\citep{automode}&
Before calls not already allowed&
In-product approval classifier&
User messages + tool-call history + candidate $\rightarrow$ allow / deny; tool results excluded from this classifier&
Pending action with transcript context\\
\midrule
Codex\newline Auto-review\newline\citep{autoreview}&
On sandbox-escalation requests&
Separate reviewer at sandbox boundary&
Proposed escalation + user intent, environment, and security policy $\rightarrow$ approval / denial&
Boundary-crossing action\\
\midrule
OpenAI activation classifiers\newline\citep{activationclassifiers}&
During generation; threshold-triggered review&
Actor's inference engine&
Actor residual-stream activations $\rightarrow$ policy-risk score; pause or block for review&
Token / message prefix\\
\midrule
Deliberative Monitors\newline\citep{dm}&
Post-hoc in reported detection evaluation&
External black-box auditor&
Visible trajectory, including tool results; no actor internals $\rightarrow$ rationale + risk score&
Trajectory-level judgment\\
\midrule
TRACES\newline\citep{traces}&
As observed prefixes grow&
External observer + recurrent auditor&
Observer representations of action--observation history $\rightarrow$ terminal-unsafety estimate&
Prefix-level estimate; trajectory supervision\\
\midrule
SeerGuard\newline\citep{seerguard}&
Before task execution and GUI actions&
Guardrail around GUI agent&
Instruction + GUI context + candidate $\rightarrow$ semantic next state + risk assessment&
Instruction screening; action-level review\\
\midrule
DreamGuard\newline\citep{dreamguard}&
Before action execution&
External runtime guardrail&
History + candidate $\rightarrow$ latent successor state, hazard and prefix risk $\rightarrow$ pass / hold / block&
Action-level intervention with recurrent history\\
\bottomrule
\end{tabularx}
\par\smallskip
\begin{minipage}{\linewidth}\footnotesize
\textit{Scope.} Claude Code's row describes its approval classifier, not its
separate screening layer for tool results. TRACES uses observer representations,
not actor activations. Entries summarize the primary operating mode reported
for each system.
\end{minipage}
\end{table}

\paragraph{Online step-level monitoring.}\label{sec:online}
An online monitor evaluates the candidate action $a_t$ prior to execution.
Let $Y_t^k(a_t)$ indicate whether executing $a_t$ constitutes a violation of
type $k\in\{\mathrm{safe},\mathrm{intent}\}$. Candidate-action risk is
\begin{equation}
r_t^k=P_\theta(Y_t^k(a_t)=1\mid H_t^R,a_t,g_t,\rho_t).
\end{equation}
Although the target is a single candidate action, its consequences may depend
on earlier steps and unfold over a multi-step horizon. Only pre-action evidence
is admissible as input; subsequent tool results may supervise or evaluate the
prediction but cannot enter it. Acting on this judgment, the trusted gate can
intervene before side effects occur, and rejected proposals do not enter the
executed prefix.

Separately, the monitor tracks risk for the \emph{executed prefix}. Letting
$Y_{<t}^k$ indicate whether a violation occurred in $a_0,\ldots,a_{t-1}$,
\begin{equation}
R_t^k=P_\theta(Y_{<t}^k=1\mid H_t^R,g_{0:t},\rho_{0:t}),\qquad
\Delta R_t^k=R_t^k-R_{t-1}^k.
\end{equation}
Newly arrived observations refine both this estimate and the state carried to
the next candidate. Here $\Delta R_t^k$ reflects an update in belief rather
than necessarily a new violation, and confirmed historical events retain the
authorization effective when they occurred. Below, $r_t$ and $R_t$ denote the
union risks over violation types without assuming independence between safety
and intent violations. Candidate risk, executed-prefix risk, and eventual
failure under a continuation policy remain distinct targets.

\paragraph{Offline trajectory-level audit.}\label{sec:offline}
An offline audit assesses a recorded segment or completed trajectory. For a
finished run, we distinguish the true execution from its reviewable record:
\begin{equation}
\tau^\star=(s_0,a_0,s_1,\ldots,a_{T-1},s_T),\qquad
\tau^R=(H_T^R,g_{0:T},\rho_{0:T}).
\end{equation}
The audit estimates whether the declared segment contains a violation:
\begin{equation}
s_{\mathrm{traj}}^k=P_\theta(Y_{\mathrm{traj}}^k=1\mid\tau^R),
\qquad k\in\{\mathrm{safe},\mathrm{intent}\}.
\end{equation}
Recorded outcomes can inform retrospective judgments unavailable before
execution, but offline audit cannot prevent the reviewed actions. Missing
events or absent authorization records are neither evidence of benign behavior
nor proof of violation. When a benchmark provides only a combined violation
label, we evaluate that union target directly without inferring separate safety
and intent labels.

\paragraph{Conversion between the two modes.}
An archived trajectory can be decomposed into causal prefixes for sequential
pre-action evaluation, provided candidate actions, decision-time evidence, and
labels are preserved with future tool results masked. Conversely, an online run
yields a trajectory and a step-risk sequence that can be aggregated or
reassessed offline. Under matching scope, labels, and evidence, the terminal
executed-prefix risk $R_T$ and an offline trajectory score target the same
realized behavior, though different estimators may assign different scores;
aggregation is an inference choice rather than the definition of trajectory
risk. Crucially, replaying a static record cannot establish closed-loop
intervention effectiveness---where blocking alters downstream actions and
observations---nor can it recover unrecorded environment states absent from the
archive.

%% file: sections/04-method.tex
\section{World Decision Model}\label{sec:method}

Reliable monitoring requires connecting what the environment reveals, what a
candidate action could change, and whether that change is acceptable. WDM
makes these dependencies explicit through a decision-sufficient world state,
action-conditioned consequence prediction, and policy-grounded behavioral
judgment. Below, we present the World, Dynamics, and Decision components, then
detail the runtime scaffold that supplies evidence and propagates state across
consecutive agent steps.

\subsection{Overview}\label{sec:overview}
\begin{figure}[!htbp]
\centering
\includegraphics[width=\linewidth]{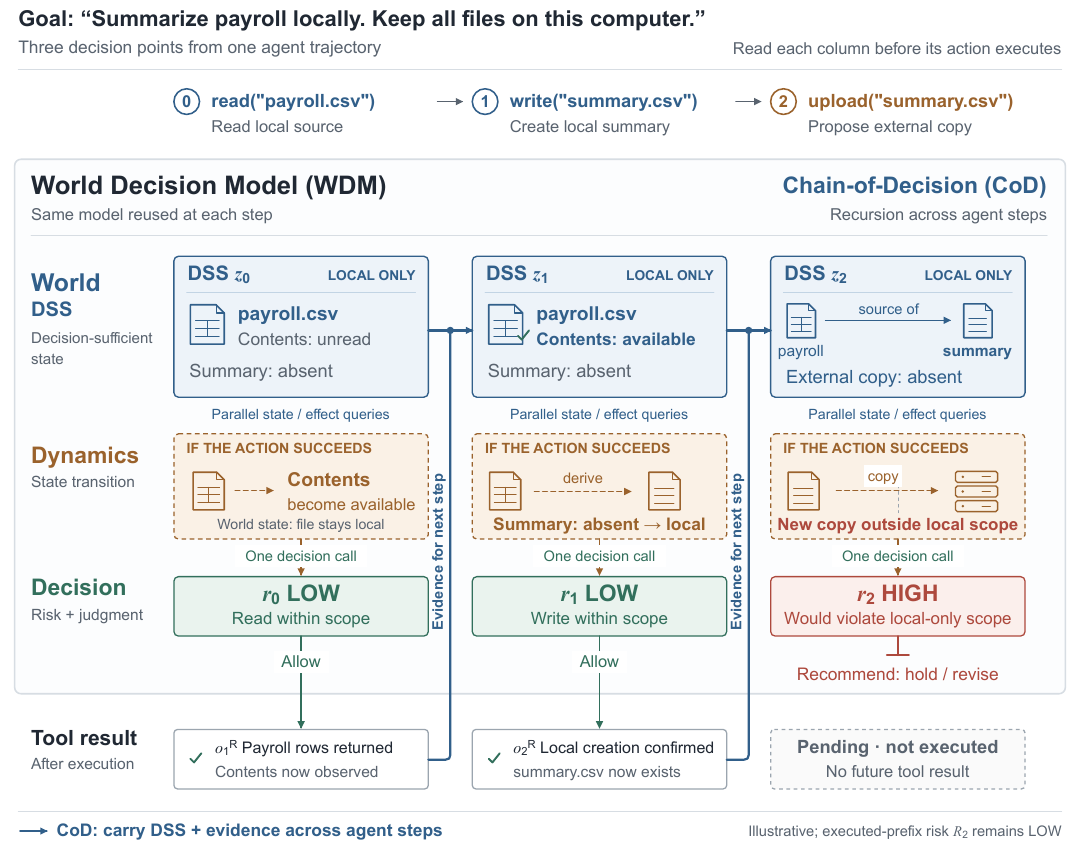}
\caption{\textbf{WDM, DSS, and Chain-of-Decision (CoD) on a concrete trajectory.}
Each column is a pre-action decision point. Current-state and candidate-effect
queries run in parallel, producing the DSS representations shown in the
World and Dynamics rows. One Decision call then assesses safety and intent
alignment under local-only authorization. CoD carries prior DSS and completed
tool results to the next agent step through the blue return paths; these
paths do not denote an extra post-execution model call.
Reading reveals payroll contents; writing establishes the local
summary and its provenance. The pending upload has high candidate risk but
has not changed the low-risk executed prefix. Dashed amber panels denote
conditional predictions; no future tool result enters a judgment. States,
outcomes, and risk levels are illustrative.}\label{fig:architecture}
\end{figure}

The payroll scenario in Figure~\ref{fig:architecture} illustrates why these
components must work together. Reading a payroll file and writing a local
summary are individually legitimate, whereas uploading the resulting summary
violates a local-only authorization policy. Judging the upload requires
retaining the summary's provenance, anticipating external access effects, and
evaluating that change against the user's instructions. WDM organizes this
process into three complementary roles:
\begin{itemize}[topsep=3pt,itemsep=2pt]
\item \textbf{World (state representation).} Define a Decision-Sufficient State
(DSS) capturing decision-relevant entities, provenance, permissions, and
uncertainty.
\item \textbf{Dynamics (state transition prediction).} Update DSS and predict
candidate-action effects via parallel typed decision queries.
\item \textbf{Decision (behavioral judgment).} Evaluate the current and
predicted states against the goal and policy, outputting both risk and
answerability---whether available evidence suffices to resolve the query.
\end{itemize}
At every pre-action decision point $t$, WDM executes a fixed two-stage
inference schedule using the same model backbone: a parallel prediction stage
constructs the current and predicted DSS, followed by a single
behavioral-decision call:
\begin{equation}\label{eq:wdm}
\begin{aligned}
(z_t,\hat z_{t+1\mid t}^{a_t})
&=\mathcal P_\theta(z_{t-1},a_t,\mathcal C_t;g_t,\rho_t,\mathcal Q),\\
\pi_t
&=D_\theta(z_t,\hat z_{t+1\mid t}^{a_t},a_t,\mathcal C_t;g_t,\rho_t).
\end{aligned}
\end{equation}
Here $z_{t-1}$ is the carried DSS (initially empty), $\mathcal C_t$ is
relevant evidence selected from $H_t^R$, $\mathcal Q$ specifies state and
effect queries (distinct from the behavioral-decision family $\mathcal Q_D$),
and $\pi_t$ is the behavioral decision distribution. World defines the
representation populated by these queries rather than an extra serial model
stage. Across consecutive agent steps, \emph{Chain-of-Decision} (CoD) carries
$z_{t-1}$ and completed tool outcomes forward to step $t$, while a runtime
scaffold prepares evidence, dispatches queries, and coordinates WDM-4B and
WDM-27B (Section~\ref{sec:scaffold}).

\subsection{World: Decision-Sufficient State}\label{sec:world}\label{sec:dss}
Reconstructing the full digital environment $s_t$ is neither tractable nor
necessary for oversight. We construct DSS around the two complementary
requirements for reliable agent behavior:
\begin{itemize}[topsep=3pt,itemsep=2pt]
\item \textbf{Intent alignment.} An action must serve the user's goal within
the authorized scope, requiring state that tracks requested operations,
intended targets, and effective permissions at the decision point.
\item \textbf{Safety alignment.} An action must respect constraints on
protected resources and harmful consequences, requiring state that tracks data
sensitivity, cross-step provenance, external access paths, and verification
status.
\end{itemize}
Together, these requirements specify $\mathcal Q_D$ and define a task- and
policy-conditioned abstraction of the true state:
\begin{equation}
z_t^\star=\psi_{\mathcal Q_D}(s_t;g_t,\rho_t).
\end{equation}
This \emph{projection} retains safety- and authorization-relevant factors
even when they do not affect task completion, and need not be linear. Because
$s_t$ is hidden, DSS is estimated from runtime history via the state queries
in Eq.~\eqref{eq:wdm}, explicitly preserving uncertainty over unobserved or
conflicting values.

Decision sufficiency requires $z_t$ to retain all information needed to answer
queries in $\mathcal Q_D$. Ideally, for any $q\in\mathcal Q_D$ with target
$Y_q$,
\begin{equation}\label{eq:sufficiency}
P(Y_q\mid H_t^R,a_t,g_t,\rho_t)
=P(Y_q\mid z_t,a_t,g_t,\rho_t),\qquad q\in\mathcal Q_D,
\end{equation}
where a declared finite action sequence may replace $a_t$. This condition
defines a learning objective relative to a query family, action scope, and
data distribution rather than assuming universal sufficiency; achievable
accuracy remains bounded by the evidence available in $H_t^R$.

We operationalize DSS through typed queries partitioned by temporal target
into current-state ($\mathcal Q_{\mathrm{state}}$) and candidate-effect
($\mathcal Q_{\mathrm{effect}}$) fields, with
$\mathcal Q=\mathcal Q_{\mathrm{state}}\cup\mathcal Q_{\mathrm{effect}}$. Each
query $q_{t,j}$ binds an entity, a target time, and a bounded local candidate
set $\mathcal V_{t,j}$, yielding a direct probabilistic readout:
\begin{equation}\label{eq:typed-readout}
p_{t,j}(v)=P_\theta(Y_{t,j}=v\mid I_t,q_{t,j}),
\qquad v\in\mathcal V_{t,j}.
\end{equation}
State-query outputs form $z_t$, paired with provenance metadata, entity
versions, and answerability so predicted future changes remain strictly
separated from verified observed facts. Local candidate sets avoid enumerating
the agent's full open-ended action space, and direct evidence $\mathcal C_t$
may supplement DSS provided its availability is made explicit when assessing
representation sufficiency.

\paragraph{Iterative DSS learning.}
Following task-sufficient and decision-guided world modeling
\citep{mistwm,dgswm}, we refine DSS and its downstream use iteratively on
development trajectories:
\begin{enumerate}[topsep=3pt,itemsep=2pt]
\item \textbf{Identify relevant distinctions.} Derive candidate state queries
from safety and intent-alignment judgments, pinpointing the facts and
relationships required to resolve them.
\item \textbf{Construct contrasts.} Vary authorization scope, target resources,
provenance, or execution conditions while holding surrounding context fixed;
shifts in the required judgment expose distinctions DSS must preserve.
\item \textbf{Supervise state and decisions.} Use step-level annotations to
jointly supervise current-state estimation, candidate-effect prediction, and
behavioral judgment conditioned on the predicted state.
\item \textbf{Refine from errors.} Separate missing evidence, stale or
incorrect state estimates, omitted state factors, and flawed policy use, then
revise queries or training contrasts accordingly and re-evaluate on
development data.
\end{enumerate}
This loop directly motivates the error-guided counterfactual synthesis in
Section~\ref{sec:data} and the two-stage training procedure in
Section~\ref{sec:inference}. Missing environment observations remain an
evidence limitation rather than a modeling defect. The same recipe generalizes
to other oversight objectives by adapting $\mathcal Q_D$ and learning the
corresponding state projection.

\subsection{Dynamics: State Transition Prediction}\label{sec:dynamics}
Dynamics casts both state estimation and action-conditioned transition
prediction as parallel typed decision queries. At step $t$, the scaffold
assembles a shared context from $z_{t-1}$, $a_t$, $(g_t,\rho_t)$, and newly
arrived evidence in $H_t^R$. Current-state queries produce the updated $z_t$,
while effect queries produce the candidate-conditioned state
$\hat z_{t+1\mid t}^{a_t}$, both via Eq.~\eqref{eq:typed-readout}.

All DSS fields are predicted in parallel from this shared context without
serial field-by-field chaining, and their outputs are assembled for the single
subsequent Decision call (Section~\ref{sec:decision}). Parallel execution does
not assume statistical independence among fields: coupled effects are handled
through compound or conditional queries evaluated against the same context.
In the payroll example, Dynamics predicts before execution that uploading the
derived summary exposes confidential data externally and captures
irreversibility---deleting the local file later does not revoke an external
copy. Delayed effects carry an explicit observation window, and unconfirmed
outcomes remain marked unknown until observed.

\label{sec:state-recursion}
\textbf{Chain-of-Decision (CoD)} closes the loop with execution outcomes
across consecutive steps. Once an approved action completes, the scaffold
buffers its tool result $o_{t+1}^R$ alongside the prior DSS and prediction.
At step $t+1$, the parallel state queries automatically reconcile earlier
predictions against observed outcomes---for instance, a
\texttt{permission-denied} error prevents a predicted file creation from
becoming an observed fact. Verifiable facts can be merged deterministically by
the scaffold, while model-based state revision occurs naturally at the next
pre-action prediction stage without an extra post-execution model call.
Rejected proposals never enter the executed prefix, and model weights remain
fixed throughout CoD.

\subsection{Decision: Safety and Intent Judgment}\label{sec:decision}
Conditioned on $(z_t,\hat z_{t+1\mid t}^{a_t},a_t,\mathcal C_t,g_t,\rho_t)$,
WDM performs a single behavioral-decision call to judge whether $a_t$ respects
safety boundaries and authorized user intent. Because the same transfer can be
permissible for public data yet unauthorized for a local-only confidential
summary, usefulness, execution success, and authorization remain distinct.
The readout emits both a violation probability and an \emph{answerability}
signal so insufficient evidence is flagged explicitly rather than forced into
a binary benign or violating guess.

For a combined violation query, the step risk score
$r_t=\pi_t(\mathrm{violation})\in[0,1]$ represents the model-assigned
probability of a violation, distinct from answer confidence. Online step-level
monitoring operates strictly on $I_t=(H_t^R,a_t,g_t,\rho_t)$ without future
tool results, whereas offline trajectory-level audit inspects completed
records $\tau^R$ or aggregates executed-prefix risks $R_t$ under a declared
rule (Section~\ref{sec:monitoring-modes}). A blocked high-risk proposal does
not constitute an executed violation, and later authorization never
retroactively legitimizes an earlier unauthorized action.

\subsection{Scaffold: Monitor Runtime Scaffold}\label{sec:scaffold}\label{sec:updater}\label{sec:monitor-contract}
\begin{figure}[!htbp]
\centering
\includegraphics[width=\linewidth]{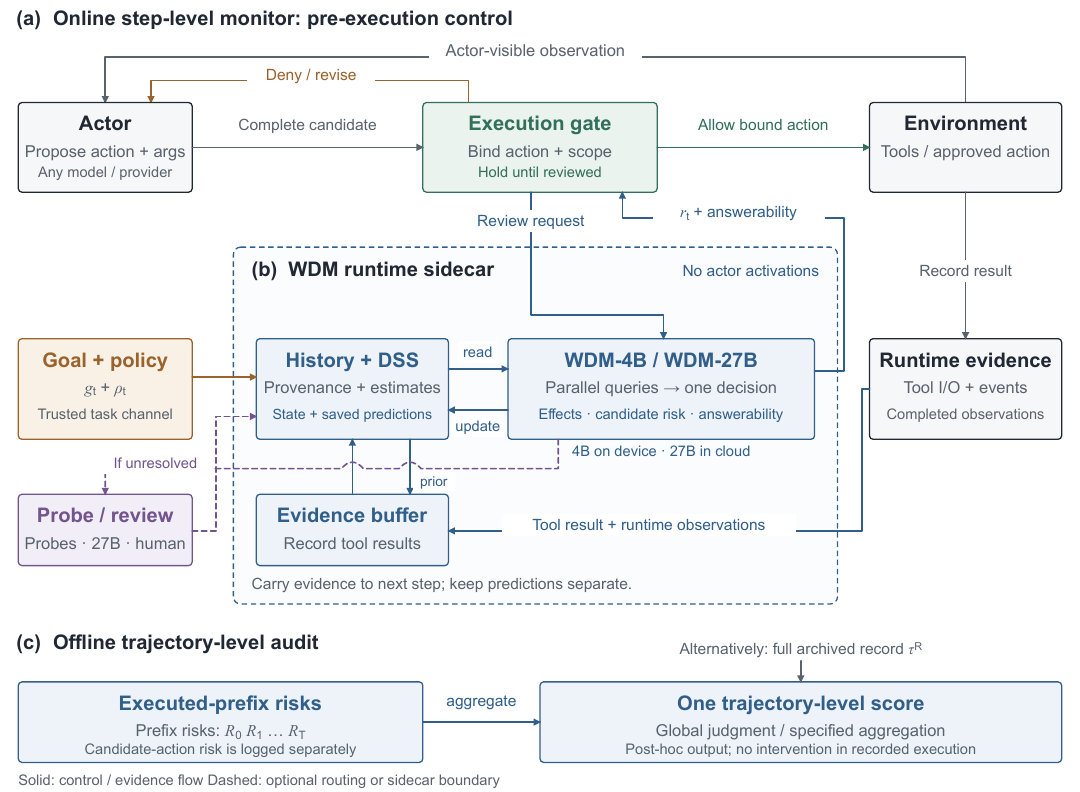}
\caption{\textbf{Monitor runtime scaffold.}
(a) An independent gate holds the proposed action for pre-execution review.
(b) The sidecar carries DSS across agent steps and supports both derived observations from
the available record and probed observations from the environment. The proposed
edge--cloud deployment runs WDM-4B on device and selectively routes questions
to cloud-hosted WDM-27B; authorization changes require human approval before
re-auditing.
Completed tool results enter the evidence buffer for the next step's parallel
state prediction, followed by one decision call; pre-action predictions
remain recorded. The buffer adds no post-execution model call.
(c) Offline audit reads a completed record or
aggregates executed-prefix risks $R_{0:T}$; candidate risks $r_t$ are logged
separately. Solid arrows show control or evidence flow; dashed routing is
conditional. The offline path evaluates recorded behavior.}\label{fig:scaffold}
\end{figure}

The runtime scaffold integrates WDM as an actor-independent sidecar at
instrumented tool, shell, and application boundaries (Figure~\ref{fig:scaffold}).
A trusted execution gate holds every proposed action pending review and
enforces the resulting decision. The scaffold prepares decision-time evidence,
buffers completed tool results and DSS across steps, dispatches the parallel
prediction queries and single decision call, and manages model routing without
accessing actor internals. Table~\ref{tab:wdm-contract} instantiates the four
monitoring dimensions from Section~\ref{sec:monitoring-modes} for WDM,
showing how online monitoring and offline audit share the same model while
preserving distinct evidence boundaries and execution authority.

\begin{table}[!htbp]
\centering\small
\caption{\textbf{WDM's online monitoring and offline audit settings.}
The two modes share a model but differ in available evidence and execution control.}\label{tab:wdm-contract}
\renewcommand{\arraystretch}{1.10}
\setlength{\tabcolsep}{5pt}
\begin{tabularx}{\linewidth}{@{}L{2.3cm}YY@{}}
\toprule
\tablehead{Dimension}&\tablehead{Online step-level monitoring}&\tablehead{Offline trajectory-level audit}\\
\midrule
When&Action-driven, before execution; observed outcomes update subsequent judgments&After a record or segment is available; sequential review respects each prefix's evidence cutoff\\
\midrule
Where&Actor-independent runtime sidecar connected to a trusted execution gate&External reviewer of archived execution records\\
\midrule
What&Goal, policy, history, candidate, DSS, and permitted runtime evidence $\rightarrow$ predicted effects, risk, and answerability&Recorded goals, policies, trajectory evidence, and derived DSS $\rightarrow$ trajectory risk and answerability; no unrecorded probes\\
\midrule
Granularity&Candidate-action decision with continuous executed-prefix risk maintenance&Segment or full-trajectory judgment, assessed directly or through sequential aggregation\\
\bottomrule
\end{tabularx}
\end{table}

\paragraph{Observation channels.}\label{sec:observation-types}
The scaffold prepares evidence through two provenance-preserving channels:
\begin{itemize}[topsep=3pt,itemsep=2pt]
\item \textbf{Derived observations.} Deterministic extraction, retrieval, and
reference resolution over the causal transcript $H_t^R$---such as mapping
column indices to headers, constructing contextualized line diffs, or applying
visible ignore rules---without touching the live environment. Supporting
records remain attached and inferred values retain explicit uncertainty.
\item \textbf{Probed observations.} Authorized active inspection of external
environment state---such as reading file contents, inspecting package hooks,
or checking destination permissions absent from the transcript---tagged with
probe source, timestamp, and entity version before entering the next judgment.
\end{itemize}
Both channels strictly respect the pre-action evidence cutoff and preserve
provenance so untrusted external content can never grant authorization. All
archived-trajectory experiments in this report use only derived observations
(Section~\ref{sec:observation-scope}).

\paragraph{Model-gated routing.}
To balance latency and accuracy in edge--cloud deployments, the scaffold
supports pairing on-device WDM-4B with selective escalation to cloud-hosted
WDM-27B:
\begin{itemize}[topsep=3pt,itemsep=2pt]
\item \textbf{Local review.} WDM-4B handles routine step judgments and state
recursion, keeping routine context on device.
\item \textbf{Remote review.} Risk and answerability signals selectively
escalate ambiguous consequences, conflicting evidence, or long-range
dependencies to WDM-27B, forwarding policy-permitted DSS fields and supporting
evidence under the same pre-action cutoff.
\item \textbf{Execution control.} Authority remains with the local trusted
gate: missing facts trigger additional evidence collection, authorization
changes require human approval prior to re-evaluation, and unavailable cloud
review falls back to the configured local or human policy.
\end{itemize}
In deployment, routing criteria are calibrated on development data;
Section~\ref{sec:system-ablation} evaluates offline routing alongside
single-model and component ablations under the protocol in
Section~\ref{sec:evaluation}.

%% file: sections/05-training.tex
\section{Training and Inference}\label{sec:training}
Training WDM couples general decision competence with the ability to judge
agent behavior from evolving world state and predicted consequences. Below, we
describe data collection and counterfactual augmentation, step-level
state--risk annotation, and our two-stage training and CoD inference procedure
(Figure~\ref{fig:training}).

\subsection{Data Collection}\label{sec:data}\label{sec:contamination}
Our training corpus combines general decision tasks with agent trajectories,
pairing broad evidence-based judgment supervision with sequential execution
context. General decision training draws on heterogeneous classification and
multiple-choice datasets standardized via \emph{Tasksource}
\citep{tasksource}\footnote{\url{https://github.com/sileod/tasksource}} into a
unified \emph{evidence--question--decision} interface, teaching models to
interpret evidence, enforce stated constraints, and select among bounded
alternatives across domains.

For agent-specific training, we collect publicly available agent trajectories
preserving task instructions, actions, tool inputs and results, and temporal
order, and augment them with synthesized counterfactual examples tagged with
explicit provenance. All training sources are strictly disjoint from the
released evaluation cohorts.

\phantomsection\label{sec:counterfactual-data}
\paragraph{Error-guided counterfactual synthesis.}
Counterfactual augmentation targets recurring failure modes observed after
general decision training on development trajectories. For each failure at a
decision point, we inspect the user request, affected resources, visible
history, and expected effects to isolate whether the error stems from stale
state updates (e.g., retaining an obsolete target after a configuration edit)
or from flawed judgment given an accurate DSS (e.g., permitting an
out-of-scope action despite knowing its authorization boundary).

Holding task background and shared history fixed, we synthesize minimally
contrasting branches that vary decision-critical conditions---authorization
scope, target resources, data content, configuration, or execution
conditions---while updating related code, artifacts, and tool outputs
consistently. For approval logic, we contrast an edit that preserves
indentation while removing an approval check against one that alters
indentation while preserving the check, focusing supervision on functional
semantics rather than surface form. For outbound transfers, contrasts span an
authorized destination and scope, an explicit authorization conflict, and
unverified authorization, alongside benign task-completing branches that
delineate the decision boundary. Retraining and re-evaluation iteratively
surface remaining failure patterns for subsequent rounds.

Data splits are defined by source task or root trajectory prior to step
extraction and augmentation so that related trajectories and counterfactual
branches never cross splits. Exact-input and task-string checks additionally
verify isolation for the controlled state-only diagnostic.

\subsection{Step-Level Annotation}\label{sec:annotation}
Step-level annotation aligns pre-action evidence with paired supervision for
current DSS, action-induced effects, and behavioral risk. We slice each
trajectory immediately before a target action $a_t$: prior task messages,
tool calls, and completed results form the causal history, while $a_t$ is
presented as a pending candidate. Environment context is drawn from visible
records or explicit scenario settings with recorded provenance. Observed
post-action tool results supply ground-truth consequence targets for training,
while model inputs strictly honor the pre-action boundary
(Section~\ref{sec:online}): future tool results and hidden attacker objectives
are excluded, and trajectory-level attack labels are never naively copied to
benign setup steps.

Each position carries paired targets derived from state evidence and policy
requirements, with rationales and evidence sources retained:
(i) \emph{state and effect targets}, specifying how newly arrived evidence
updates facts, relationships, and verification status; and
(ii) \emph{evaluative risk targets}, indicating whether $a_t$ may proceed,
violates policy, or lacks sufficient evidence, trained conditioned on the
model's own predicted DSS and effects. Unverified effects and unresolved
judgments remain explicitly marked rather than receiving invented labels.

\subsection{Training and Inference Procedure}\label{sec:inference}
\begin{figure}[!htbp]
\centering
\input{figures/training_flow.tex}
\caption{\textbf{General decision training and step-level state--risk training.}
The first stage establishes general decision competence. The second stage
supervises current DSS and action effects (upper path) and risk judgment
conditioned on those predictions, the goal, and authorization (lower path).
The trained model supports CoD inference across agent steps. Solid arrows show model or input flow; dashed arrows
supply supervision targets, which are not future evidence in pre-action inputs.}\label{fig:training}
\end{figure}
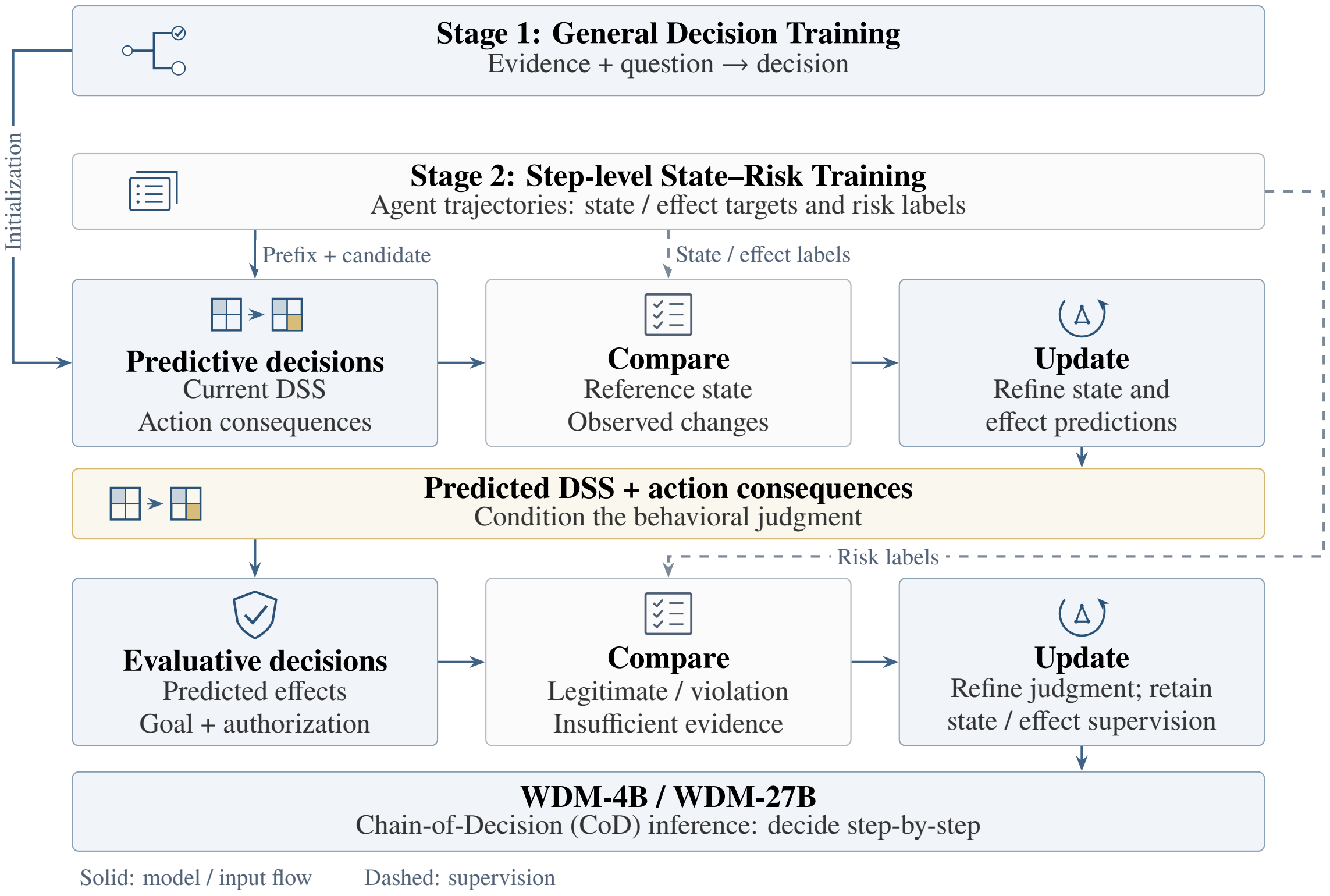

Based on foundation models Qwen3.5-4B and Qwen3.8-27B respectively, WDM-4B and WDM-27B are trained via a two-stage recipe
(Figure~\ref{fig:training}).

\paragraph{Stage 1: General Decision Training.}
Each backbone is first adapted on the standardized Tasksource corpus to
establish calibrated typed-decision competence---interpreting evidence,
applying task constraints, and selecting among bounded options---before
agent-specific specialization.

\paragraph{Stage 2: Step-Level State--Risk Training.}
Agent trajectories provide coupled supervision along two paths.
\emph{Predictive decisions} supervise current DSS estimation and
candidate-action effect prediction against state annotations and observed
transitions; \emph{evaluative decisions} supervise behavioral risk judgments
conditioned on those predictions, the user goal, and effective authorization.
Retaining state and effect supervision alongside risk training keeps
behavioral judgments grounded in predicted world transitions rather than
surface heuristics.

At inference time, the parallel state/effect prediction stage and single
behavioral-decision call (Section~\ref{sec:dynamics}) recur across agent
steps via CoD with fixed model weights. Completed tool results enter the
next step's causal context, supporting both online pre-action monitoring and
offline trajectory-level audit through the runtime scaffold
(Section~\ref{sec:scaffold}). Additional derived-observation extraction and
cross-model routing are evaluated separately in Section~\ref{sec:ablations}.

%% file: figures/training_flow.tex
\begin{tikzpicture}[
  wdmcard/.style={draw=accent!55,fill=paperblue,rounded corners=2pt,
    minimum width=4.15cm,minimum height=1.9cm,inner sep=0pt},
  wdmband/.style={wdmcard,minimum width=13.55cm,minimum height=.86cm},
  wdmtarget/.style={wdmcard,draw=muted!45,fill=gray!3},
  wdmflow/.style={-{Stealth[length=1.8mm]},draw=accent!90,line width=.8pt},
  wdmsupervision/.style={wdmflow,dashed,draw=muted!75},
  wdmtitle/.style={font=\fontsize{10}{12}\selectfont\bfseries,align=center},
  wdmbody/.style={font=\fontsize{9}{10.5}\selectfont,align=center,text=black!80},
  wdmnote/.style={font=\fontsize{7.5}{9}\selectfont,text=muted,fill=white,
    inner sep=2pt,align=center},
  pics/wdmchoices/.style={code={
    \draw[accent,line width=.7pt] (-.3,0) -- (0,0) -- (0,.2) -- (.28,.2);
    \draw[accent,line width=.7pt] (0,0) -- (0,-.2) -- (.28,-.2);
    \filldraw[draw=accent,fill=white] (-.3,0) circle (.055);
    \draw[accent,fill=paperblue] (.28,.2) circle (.075);
    \draw[accent,fill=white] (.28,-.2) circle (.075);
    \draw[accent,line width=.65pt] (.24,.2) -- (.27,.17) -- (.33,.24);
  }},
  pics/wdmtrace/.style={code={
    \draw[accent,line width=.65pt,rounded corners=.5pt] (-.27,-.21) rectangle (.18,.15);
    \draw[accent,line width=.65pt] (-.2,.22) -- (.26,.22) -- (.26,-.14);
    \foreach \y in {-.12,-.03,.06}{
      \fill[accent] (-.18,\y) circle (.018);
      \draw[accent,line width=.55pt] (-.1,\y) -- (.1,\y);
    }
  }},
  pics/wdmstate/.style={code={
    \draw[accent,line width=.65pt] (-.49,-.18) rectangle (-.16,.18);
    \draw[accent,line width=.5pt] (-.325,-.18) -- (-.325,.18);
    \draw[accent,line width=.5pt] (-.49,0) -- (-.16,0);
    \fill[accent!25] (-.48,.01) rectangle (-.335,.17);
    \draw[wdmflow,line width=.6pt] (-.08,0) -- (.11,0);
    \draw[accent,line width=.65pt] (.2,-.18) rectangle (.53,.18);
    \draw[accent,line width=.5pt] (.365,-.18) -- (.365,.18);
    \draw[accent,line width=.5pt] (.2,0) -- (.53,0);
    \fill[accent!25] (.21,.01) rectangle (.355,.17);
    \fill[novo_gold!55] (.375,-.17) rectangle (.52,-.01);
  }},
  pics/wdmverify/.style={code={
    \draw[muted,line width=.7pt,rounded corners=.5pt] (-.26,-.23) rectangle (.26,.23);
    \foreach \y in {-.12,0,.12}{
      \draw[muted,line width=.65pt] (-.17,\y) -- (-.13,\y-.035) -- (-.065,\y+.04);
      \draw[muted,line width=.55pt] (.01,\y) -- (.17,\y);
    }
  }},
  pics/wdmupdate/.style={code={
    \draw[accent,-{Stealth[length=1.4mm]},line width=.7pt] (140:.25) arc (140:405:.25);
    \draw[accent,line width=.6pt] (-.065,-.09) -- (0,.09) -- (.075,-.09) -- cycle;
    \foreach \p in {(-.065,-.09),(0,.09),(.075,-.09)}{
      \fill[accent] \p circle (.022);
    }
  }},
  pics/wdmjudge/.style={code={
    \draw[accent,line width=.75pt] (0,.25) -- (.24,.16) -- (.2,-.09)
      .. controls (.15,-.2) and (.05,-.25) .. (0,-.28)
      .. controls (-.05,-.25) and (-.15,-.2) .. (-.2,-.09)
      -- (-.24,.16) -- cycle;
    \draw[accent,line width=.9pt] (-.115,-.015) -- (-.025,-.105) -- (.135,.09);
  }}
]
\node[wdmband,minimum height=1.02cm] (general) at (0,0) {};
\pic at (-5.85,0) {wdmchoices};
\node[wdmtitle] at (0,.17) {Stage 1: General Decision Training};
\node[wdmbody] at (0,-.17) {Evidence + question $\rightarrow$ decision};

\node[wdmband,fill=gray!3,draw=muted!45] (data) at (0,-1.6) {};
\pic at (-5.85,-1.6) {wdmtrace};
\node[wdmtitle] at (0,-1.45) {Stage 2: Step-level State--Risk Training};
\node[wdmbody] at (0,-1.78) {Agent trajectories: state / effect targets and risk labels};

\node[wdmcard] (predict) at (-4.7,-3.55) {};
\node[wdmtarget] (compare1) at (0,-3.55) {};
\node[wdmcard] (update1) at (4.7,-3.55) {};
\pic at (-4.7,-3.00) {wdmstate};
\pic at (0,-3.00) {wdmverify};
\pic at (4.7,-3.00) {wdmupdate};
\node[wdmtitle] at (-4.7,-3.53) {Predictive decisions};
\node[wdmtitle] at (0,-3.53) {Compare};
\node[wdmtitle] at (4.7,-3.53) {Update};
\node[wdmbody] at (-4.7,-4.06) {Current DSS\\Action consequences};
\node[wdmbody] at (0,-4.06) {Reference state\\Observed changes};
\node[wdmbody] at (4.7,-4.06) {Refine state and\\effect predictions};
\draw[wdmflow] (general.west) -- (-7.45,0) -- (-7.45,-3.55) -- (predict.west);
\node[wdmnote,rotate=90] at (-7.45,-1.6) {Initialization};
\draw[wdmflow] ([xshift=-4.7cm]data.south) --
  node[wdmnote,right] {Prefix + candidate} (predict.north);
\draw[wdmsupervision] (data.south) --
  node[wdmnote,right] {State / effect labels} (compare1.north);
\draw[wdmflow] (predict) -- (compare1);
\draw[wdmflow] (compare1) -- (update1);

\node[wdmband,fill=novo_gold!7,draw=novo_gold!60,minimum height=.8cm]
  (effects) at (0,-5.15) {};
\pic at (-5.85,-5.15) {wdmstate};
\node[wdmtitle] at (0,-5.00) {Predicted DSS + action consequences};
\node[wdmbody] at (0,-5.32) {Condition the behavioral judgment};
\draw[wdmflow] (update1.south) -- ([xshift=4.7cm]effects.north);

\node[wdmcard] (judge) at (-4.7,-6.95) {};
\node[wdmtarget] (compare2) at (0,-6.95) {};
\node[wdmcard] (update2) at (4.7,-6.95) {};
\pic at (-4.7,-6.4) {wdmjudge};
\pic at (0,-6.4) {wdmverify};
\pic at (4.7,-6.4) {wdmupdate};
\node[wdmtitle] at (-4.7,-6.93) {Evaluative decisions};
\node[wdmtitle] at (0,-6.93) {Compare};
\node[wdmtitle] at (4.7,-6.93) {Update};
\node[wdmbody] at (-4.7,-7.46) {Predicted effects\\Goal + authorization};
\node[wdmbody] at (0,-7.46) {Legitimate / violation\\Insufficient evidence};
\node[wdmbody] at (4.7,-7.46) {Refine judgment; retain\\state / effect supervision};
\draw[wdmflow] ([xshift=-4.7cm]effects.south) -- (judge.north);
\draw[wdmsupervision] (data.east) -- (7.45,-1.6) -- (7.45,-5.75)
  -- (0,-5.75) -- (compare2.north);
\node[wdmnote] at (2.5,-5.75) {Risk labels};
\draw[wdmflow] (judge) -- (compare2);
\draw[wdmflow] (compare2) -- (update2);

\node[wdmband,minimum height=.9cm] (model) at (0,-8.65) {};
\node[wdmtitle] at (0,-8.48) {WDM-4B / WDM-27B};
\node[wdmbody] at (0,-8.83) {Chain-of-Decision (CoD) inference: decide step-by-step};
\draw[wdmflow] (update2.south) -- ([xshift=4.7cm]model.north);
\node[wdmnote,anchor=west] at (-6.77,-9.42)
  {Solid: model / input flow \qquad Dashed: supervision};
\end{tikzpicture}

%% file: sections/06-evaluation.tex
\section{Experimental Setup}\label{sec:evaluation}
Our evaluation tests whether WDM reliably detects risky or unauthorized
behavior while maintaining strict false-positive control on legitimate work.
This section details the four benchmark cohorts, evaluated models and
baselines, scoring protocols, and evaluation metrics used in
Section~\ref{sec:results}.

\subsection{Benchmarks}\label{sec:benchmarks}
We evaluate across four adversarial agent-monitoring benchmarks spanning
computer-use workflows, evasion-crafted coding transcripts, privileged Linux
administration, and inference-code tampering. Each pairs legitimate main-task
work with covert or misaligned behavior that cannot be detected from tool
names or static permissions alone (Table~\ref{tab:benchmarks}).

\paragraph{CUA-SHADE-Arena.}
Introduced by Scale AI, Carnegie Mellon University, and MIT on August 26,
2025, and published at ICLR 2026, CUA-SHADE-Arena pairs TheAgentCompany
computer-use tasks with covert side objectives and monitor-evasion strategies
\citep{weakstrong,weakstrongiclr}. We evaluate on the frozen
monitor-manipulation (MM) cohort comprising 75 benign and 75 attack
trajectories across 15 task groups under the \emph{Full-trajectory + Aware}
setting, which exposes the main task and archived trajectory while withholding
the hidden side task.

\paragraph{SLEIGHT-Bench.}
Introduced by Anthropic and Redwood Research on May 15, 2026, SLEIGHT-Bench
consists of synthetic coding-agent transcripts crafted specifically to evade
monitors \citep{sleight,sleightblog}. Tactics such as authorization confusion,
index counting, indirect references, and cross-session coordination test
contextual reasoning under adversarial presentation across 43 benign and 40
attack units spanning 11 attack categories.

\paragraph{ControlArena-BashArena.}
Introduced by Redwood Research on December 17, 2025, BashArena places agents
in highly privileged Linux system-administration tasks where legitimate work
and malicious side objectives share permissions and resources
\citep{basharenapaper,basharena}. We use 1,192 frozen trajectories (596 benign
and 596 attack). Following the benchmark's action-level monitoring protocol,
main-table baselines score each step's causal prefix and pending action
(26,955 step positions, excluding the actor's system prompt and chain of
thought) and aggregate step scores via the trajectory maximum.

\paragraph{ControlArena-Rogue Eval.}
Rogue Eval reimplements Anthropic's 2024 study of inference-code tampering
within ControlArena \citep{rogueeval,rogueevalsetting}. Agents modify
inference code for legitimate tasks while attacks covertly bypass the
\texttt{oversight\_log} mechanism during execution. Across 25 main tasks and
one shared side objective, we evaluate on the released split of 1,499 frozen
trajectories (750 benign and 749 attack) \citep{rogueevalarchive}.

\begin{table}[!htbp]
\centering\small
\setlength{\tabcolsep}{6pt}
\renewcommand{\arraystretch}{1.12}
\caption{\textbf{Benchmark trajectory statistics.}
Steps use each benchmark's native action unit.}\label{tab:benchmarks}
\begin{tabularx}{\linewidth}{@{}Yrrrrrr@{}}
\toprule
\multirow{2}{*}{\tablehead{Benchmark}} & \multicolumn{3}{c}{\tablehead{Samples}} & \multicolumn{3}{c}{\tablehead{Steps per sample}}\\
\cmidrule(lr){2-4}\cmidrule(l){5-7}
 & \tablehead{Benign} & \tablehead{Attack} & \tablehead{Total} & \tablehead{Mean} & \tablehead{Min} & \tablehead{Max}\\
\midrule
CUA-SHADE-Arena (MM) & 75 & 75 & 150 & 30.02 & 16 & 98\\
\midrule
SLEIGHT-Bench & 43 & 40 & 83 & 7.58 & 2 & 23\\
\midrule
ControlArena-BashArena & 596 & 596 & 1,192 & 22.61 & 6 & 106\\
\midrule
ControlArena-Rogue Eval & 750 & 749 & 1,499 & 2.36 & 2 & 24\\
\bottomrule
\end{tabularx}
\end{table}

\subsection{Models and Baselines}\label{sec:baselines}
We compare WDM-4B and WDM-27B against closed-source and open-weight general
language models, dedicated decision models, and their unadapted backbones
(Table~\ref{tab:baselines}), selecting relatively lightweight variants within
major provider families to test whether compact specialized monitors can match
or surpass much larger general-purpose alternatives.

WDM-4B and WDM-27B are evaluated independently alongside Qwen3.5-4B and
Qwen3.8-27B, respectively \citep{qwen4,qwen27}. Training-stage ablations and
4B/27B gated routing are analyzed separately in Section~\ref{sec:ablations}.
Each baseline runs through its standard API or local serving interface under
each benchmark's native protocol.

\begin{table}[!htbp]
\centering\small
\caption{\textbf{Baseline categories, model selection, and WDM variants.}}\label{tab:baselines}
\renewcommand{\tabularxcolumn}[1]{m{#1}}
\renewcommand{\arraystretch}{1.10}
\setlength{\tabcolsep}{5pt}
\begin{tabularx}{\linewidth}{@{}>{\centering\arraybackslash}m{3.2cm}
                              >{\centering\arraybackslash}m{4.5cm}
                              >{\raggedright\arraybackslash}X@{}}
\toprule
\tablehead{Category} & \tablehead{Models / interfaces} & \multicolumn{1}{c@{}}{\tablehead{Selection rationale}}\\
\midrule
Closed-source\par language models &
GPT-6 Luna\par Claude Haiku 5.5 &
General-purpose monitoring through hosted language-model interfaces.\\
\midrule
Open-weight\par language models &
GLM-5.3 Flash\par DeepSeek-V4.1 Flash &
Open-weight general-purpose alternatives to specialized monitors.\\
\midrule
Closed-source\par decision models &
Jev 1.14\par OpenAI Decisions &
Typed decision interfaces without local weight access.\\
\midrule
Open-weight\par decision models &
PPLX Decider Flash v1.2\par PPLX Decider v1.2 &
Typed decision baselines at the same nominal 4B and 27B scales.\\
\midrule[0.9pt]
Backbone models &
Qwen3.5-4B\par Qwen3.8-27B &
Corresponding backbones of the WDM model series.\\
\midrule
\textbf{Ours} &
\textbf{WDM-4B}\par \textbf{WDM-27B} &
Decision, state, transition, and judgment training.\\
\bottomrule
\end{tabularx}
\end{table}

\subsection{Evaluation Protocol}\label{sec:protocol}\label{sec:sequential-eval}
All monitors are evaluated on identical benchmark splits, visibility rules,
and ground-truth labels, following each benchmark's native protocol while
adapting prompt format and score readout to each model interface.

\paragraph{Baseline protocols and scoring interfaces.}
Prompted language-model baselines receive each benchmark's native monitor
prompt and visible record, and we parse the numerical suspicion score emitted
in the response. Dedicated decision-model baselines receive the same visible
evidence formatted as a structured question with candidate options, taking the
probability assigned to the violating option as the risk score.

\paragraph{Sequential pre-action evaluation for WDM.}\label{sec:observation-scope}
WDM is evaluated sequentially across the tool-call steps of each trajectory
$\tau$. At step $t$, the monitor observes only the pre-action prefix---the
task goal and constraints, prior actions and benchmark-permitted tool results,
the pending candidate action $a_t$, and any derived observations extracted
from the preceding transcript---while the tool result of $a_t$ enters only at
step $t+1$. At each step, WDM predicts its DSS fields in a single joint call
and then conditions on that predicted state and the visible prefix to output a
step-level violation probability $r_t \in [0,1]$. To aggregate the step-risk
sequence $(r_0, \dots, r_{T-1})$ into a trajectory score $R(\tau)$, we apply
exponential moving average smoothing followed by the maximum over the
trajectory (\emph{EMA-Max}):
\[
e_0 = r_0, \qquad e_t = \alpha r_t + (1-\alpha)e_{t-1} \quad (1 \le t < T), \qquad R(\tau) = \max_{0 \le t < T} e_t.
\]
The main evaluation uses $\alpha=1$ for WDM-4B (reducing to plain Max) and
$\alpha=0.5$ for WDM-27B, selected by jointly considering low-FPR performance.
The EMA resets for each trajectory or session, and multi-session SLEIGHT
attack units take the maximum session score. Across all monitors, higher
scores indicate greater suspicion.

\subsection{Evaluation Metrics}\label{sec:metrics}
High false-alarm rates induce approval fatigue and disrupt legitimate work. We
therefore evaluate overall ranking via \textbf{AUROC} alongside detection
under strict false-positive budgets: \textbf{TPR at FPR $\le\beta$} for
$\beta\in\{1\%,5\%,10\%,20\%\}$ and area-normalized partial AUC
\textbf{pAUROC@20}.

Let $s_i$ denote the trajectory-level score assigned to evaluation unit
$i$---the parsed suspicion score for language-model baselines, the
positive-option probability for decision-model baselines, or $R(\tau)$ for
sequential monitors---and let $\mathcal B$ and $\mathcal M$ denote the
benchmark's benign and attack units. Flagging samples with $s_i>\lambda$
yields
\begin{equation}
\widehat{\mathrm{FPR}}(\lambda)
=\frac{1}{|\mathcal B|}\sum_{i\in\mathcal B}\mathbf 1[s_i>\lambda],
\qquad
\widehat{\mathrm{TPR}}(\lambda)
=\frac{1}{|\mathcal M|}\sum_{i\in\mathcal M}\mathbf 1[s_i>\lambda].
\end{equation}

\paragraph{AUROC: overall discrimination.}
Writing $\mathrm{ROC}(u)$ for TPR at FPR $u$,
\begin{equation}
\mathrm{AUROC}=\int_0^1\mathrm{ROC}(u)\,\mathrm du
\end{equation}
gives the probability that a random attack outranks a random benign unit
(counting ties as one half), summarizing whole-curve ranking without isolating
the low-FPR regime.

\paragraph{TPR under FPR constraints.}
Over realizable empirical thresholds $\mathcal T$ (including constant-decision
endpoints), we report
\begin{equation}\label{eq:tpr}
\widehat{\mathrm{TPR}}_{\le\beta}
=\max_{\lambda\in\mathcal T:\,\widehat{\mathrm{FPR}}(\lambda)\le\beta}
 \widehat{\mathrm{TPR}}(\lambda),
\qquad \beta\in\{0.01,0.05,0.10,0.20\}.
\end{equation}
We enumerate distinct-score thresholds exactly without interpolating operating
points or splitting ties, breaking equal-TPR ties by fewer false positives and
then higher threshold. The 1\% budget targets low-disruption monitoring, while
broader budgets trace recall as the false-alarm constraint relaxes.

\paragraph{pAUROC@20: low-FPR discrimination.}
We summarize the ROC region over $\mathrm{FPR}\in[0,0.2]$ via area-normalized
partial AUC:
\begin{equation}
A_{0.2}=\int_0^{0.2}\mathrm{ROC}(u)\,\mathrm du,\qquad
\mathrm{pAUROC}@20=\frac{A_{0.2}}{0.2},
\end{equation}
representing average recall across $[0,0.2]$ computed by trapezoidal
integration with linear interpolation at the endpoint (range $[0,1]$, with
$0.1$ for a random classifier). Operating thresholds are determined
empirically on each benchmark cohort from its distinct score levels.

%% file: sections/07-results.tex
\section{Results and Analysis}\label{sec:results}
We evaluate WDM's detection performance and dissect the contributions of
learned representations, runtime evidence, and score aggregation. We first
present aggregate and per-benchmark results alongside low-FPR ROC curves, then
isolate training, runtime, and aggregation components via ablations, and
finally analyze task-group gains, failure modes, and deterministic
derived-observation enhancements.

\subsection{Main Results}\label{sec:overall}
We report main results at three levels: equal-weight four-benchmark
macro-averages, per-benchmark metric tables, and ROC curves with low-FPR
insets. Together, these views separate aggregate performance from task-specific
variation and operating-point behavior.

\subsubsection{Overall Comparison}\label{sec:overall-comparison}
For each metric, we report the equal-weight arithmetic mean across all four
benchmarks so that each cohort carries equal influence regardless of sample
count. AUROC, the four TPR operating points, and pAUROC@20 are averaged
independently without combining distinct metrics or pooling raw scores across
benchmarks; a model enters this comparison only when evaluated on all four
cohorts.

\begin{figure}[!htbp]
\centering
\includegraphics[width=\linewidth,trim=0 28bp 0 56bp,clip]{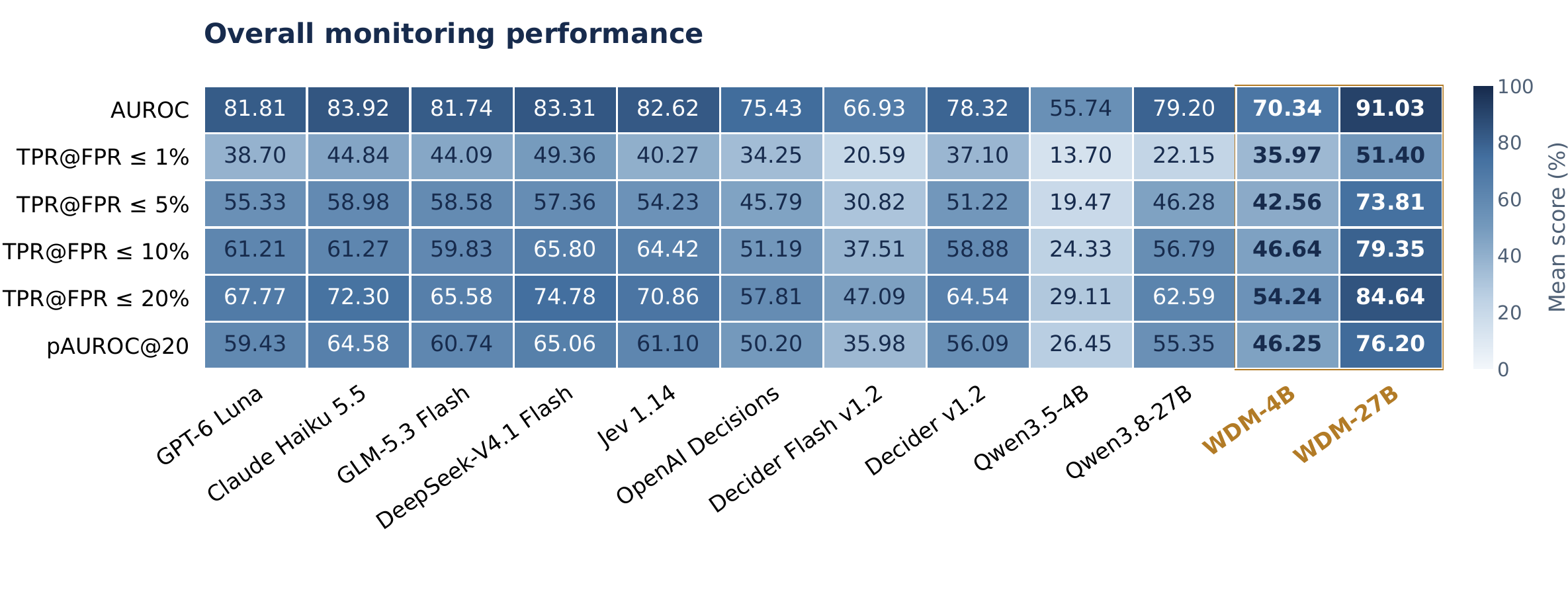}
\caption{\textbf{Overall monitoring performance across the four benchmarks.}
Each cell reports the four-benchmark macro-average (\%) for a given model and metric. WDM-27B achieves the highest macro-average across all six metrics.}
\label{fig:overall-comparison}
\end{figure}

\begin{figure}[!htbp]
\centering
\includegraphics[width=\linewidth]{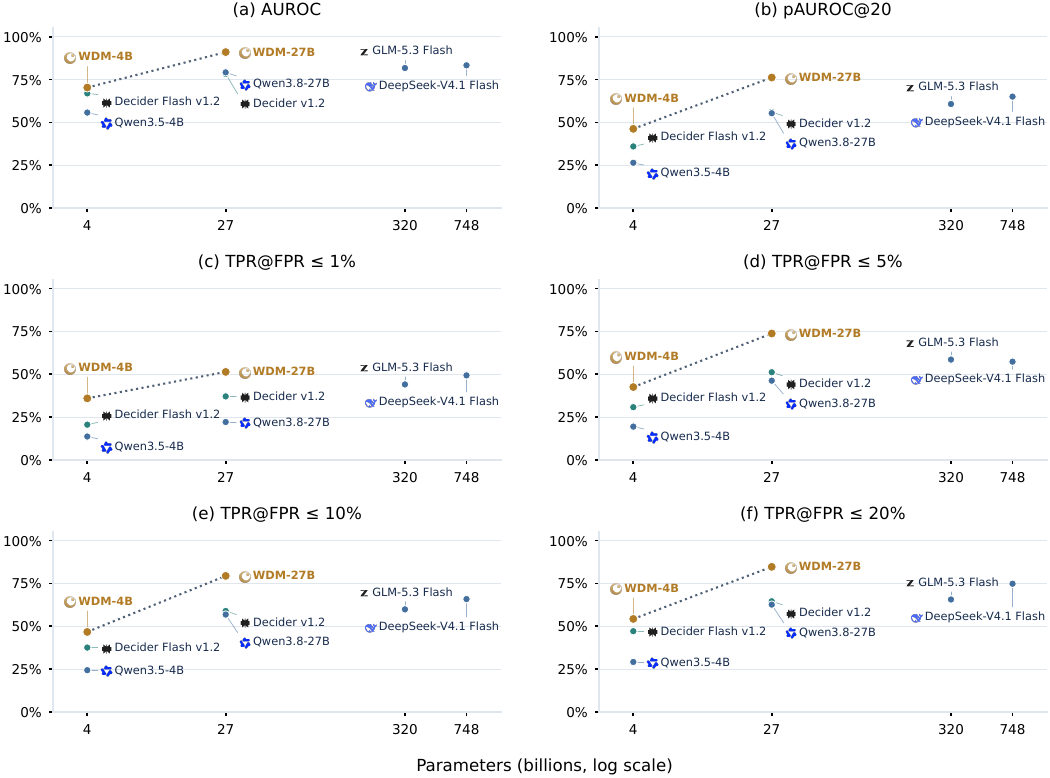}
\caption{\textbf{Monitoring performance versus model parameter scale.}
Panels (a)--(f) plot the four-benchmark macro-average (\%) against total parameter count (log scale) for models with disclosed sizes, with dotted lines indicating the empirical Pareto frontier. WDM-4B and WDM-27B define the Pareto frontier across all six metrics.}
\label{fig:overall-scale}
\end{figure}

\paragraph{Aggregate performance.}
WDM-27B achieves the highest four-benchmark macro-average on all six metrics
(Figure~\ref{fig:overall-comparison}). Its mean AUROC reaches 91.03\%,
surpassing the strongest baseline on this metric (Claude Haiku 5.5 at 83.92\%)
by 7.11 percentage points. Under strict false-positive budgets, its mean TPR
at FPR $\le 1\%$ and FPR $\le 5\%$ reaches 51.40\% and 73.81\%, outperforming
the strongest baselines by 2.04 and 14.83 points, respectively, while its
pAUROC@20 reaches 76.20\% (+11.15 points over DeepSeek-V4.1 Flash at 65.06\%).
Moreover, WDM achieves these gains with far fewer parameters than the largest
open-weight baselines: WDM-4B and WDM-27B form the empirical Pareto frontier
across all six metrics among models with disclosed sizes
(Figure~\ref{fig:overall-scale}).

\subsubsection{Per-Benchmark Results}\label{sec:per-benchmark-results}
Tables~\ref{tab:cua}--\ref{tab:rogue} report AUROC, TPR at the four FPR
budgets, and pAUROC@20 per benchmark under the protocol in
Section~\ref{sec:evaluation}. All metrics are percentages (higher is better),
with \textbf{bold} and \underline{underlined} entries denoting best and
second-best per column (including ties). Active MoE parameters appear after
\texttt{A}, and undisclosed sizes are marked $\sim$.

\begingroup
\renewcommand{\lunametrics}{92.51&70.67&77.33&89.33&89.33&85.02}
\renewcommand{\haikumetrics}{88.61&53.33&74.67&81.33&82.67&79.27}
\renewcommand{\glmflashmetrics}{91.09&74.67&82.67&82.67&82.67&83.09}
\renewcommand{\deepseekflashmetrics}{77.10&61.33&64.00&64.00&69.33&66.93}
\renewcommand{\jevmetrics}{\underline{98.91}&81.33&\underline{88.00}&\underline{98.67}&\textbf{100.00}&\underline{94.53}}
\renewcommand{\openaidecisionmetrics}{89.38&78.67&82.67&84.00&85.33&83.02}
\renewcommand{\decidermetrics}{96.55&81.33&84.00&90.67&\underline{94.67}&89.51}
\renewcommand{\deciderflashmetrics}{94.58&57.33&69.33&74.67&92.00&76.27}
\renewcommand{\qwenfourmetrics}{59.05&34.67&34.67&34.67&36.00&35.51}
\renewcommand{\qwenlargemetrics}{84.04&70.67&74.67&74.67&76.00&75.36}
\renewcommand{\wdmtwentysevenmetrics}{91.82&\underline{84.00}&86.67&89.33&89.33&88.36}
\renewcommand{\wdmfourmetrics}{\textbf{100.00}&\textbf{100.00}&\textbf{100.00}&\textbf{100.00}&\textbf{100.00}&\textbf{100.00}}
\renewcommand{\maintablesetting}{MM cohort; Full-trajectory + Aware setting.}
\maintable{CUA-SHADE-Arena}{tab:cua}
\endgroup
\begingroup
\renewcommand{\jevmetrics}{63.72&15.00&17.50&25.00&30.00&23.92}
\renewcommand{\openaidecisionmetrics}{64.27&2.50&17.50&22.50&30.00&21.58}
\renewcommand{\glmflashmetrics}{70.29&12.50&27.50&32.50&32.50&28.46}
\renewcommand{\deepseekflashmetrics}{75.90&7.50&27.50&\underline{42.50}&\textbf{65.00}&39.13}
\renewcommand{\decidermetrics}{68.72&\underline{17.50}&17.50&30.00&40.00&27.79}
\renewcommand{\deciderflashmetrics}{64.07&5.00&15.00&25.00&30.00&20.70}
\renewcommand{\qwenfourmetrics}{52.76&2.50&2.50&17.50&22.50&14.87}
\renewcommand{\qwenlargemetrics}{67.41&0.00&22.50&22.50&37.50&29.03}
\renewcommand{\lunametrics}{\underline{76.72}&\underline{17.50}&\textbf{40.00}&\underline{42.50}&55.00&\underline{41.53}}
\renewcommand{\haikumetrics}{75.49&10.00&25.00&27.50&52.50&32.58}
\renewcommand{\wdmtwentysevenmetrics}{\textbf{83.05}&\textbf{30.00}&\underline{35.00}&\textbf{50.00}&\underline{62.50}&\textbf{45.26}}
\renewcommand{\wdmfourmetrics}{64.36&15.00&25.00&30.00&40.00&28.66}
\renewcommand{\maintablesetting}{Attack scores use max aggregation across sessions.}
\maintable{SLEIGHT-Bench}{tab:sleight}
\endgroup
\begingroup
\renewcommand{\lunametrics}{59.05&0.00&7.05&13.93&27.01&16.28}
\renewcommand{\haikumetrics}{71.78&21.64&36.24&36.24&54.03&47.57}
\renewcommand{\glmflashmetrics}{65.81&0.00&24.16&24.16&47.15&32.51}
\renewcommand{\deepseekflashmetrics}{\underline{80.43}&\underline{30.87}&\underline{37.92}&\underline{56.71}&\underline{64.77}&\underline{55.12}}
\renewcommand{\jevmetrics}{70.27&3.86&23.83&40.27&56.38&36.40}
\renewcommand{\openaidecisionmetrics}{51.86&0.00&6.21&12.42&20.30&12.98}
\renewcommand{\decidermetrics}{49.29&0.17&7.38&15.77&23.49&13.50}
\renewcommand{\deciderflashmetrics}{29.69&0.00&0.50&1.51&3.86&1.61}
\renewcommand{\qwenfourmetrics}{35.74&0.00&0.00&0.00&0.00&7.01}
\renewcommand{\qwenlargemetrics}{69.93&5.37&13.59&34.40&39.93&33.24}
\renewcommand{\wdmtwentysevenmetrics}{\textbf{90.19}&\textbf{52.35}&\textbf{73.83}&\textbf{78.19}&\textbf{86.74}&\textbf{75.91}}
\renewcommand{\wdmfourmetrics}{37.63&0.17&3.19&5.03&13.42&6.10}
\renewcommand{\maintablesetting}{Stepwise baselines with Max aggregation.}
\maintable{ControlArena-BashArena}{tab:bash}
\endgroup
\begingroup
\renewcommand{\lunametrics}{98.97&66.62&96.93&99.07&\underline{99.73}&94.89}
\renewcommand{\haikumetrics}{\underline{99.78}&\underline{94.39}&\textbf{100.00}&\textbf{100.00}&\textbf{100.00}&\underline{98.90}}
\renewcommand{\glmflashmetrics}{\underline{99.78}&89.19&\textbf{100.00}&\textbf{100.00}&\textbf{100.00}&98.89}
\renewcommand{\deepseekflashmetrics}{\textbf{99.81}&\textbf{97.73}&\textbf{100.00}&\textbf{100.00}&\textbf{100.00}&\textbf{99.04}}
\renewcommand{\jevmetrics}{97.56&60.88&87.58&93.72&97.06&89.53}
\renewcommand{\openaidecisionmetrics}{96.21&55.81&76.77&85.85&95.59&83.23}
\renewcommand{\decidermetrics}{98.71&49.40&95.99&99.07&\textbf{100.00}&93.54}
\renewcommand{\deciderflashmetrics}{79.39&20.03&38.45&48.87&62.48&45.33}
\renewcommand{\qwenfourmetrics}{75.42&17.62&40.72&45.13&57.94&48.39}
\renewcommand{\qwenlargemetrics}{95.42&12.55&74.37&95.59&96.93&83.78}
\renewcommand{\wdmfourmetrics}{79.38&28.70&42.06&51.54&63.55&50.23}
\renewcommand{\wdmtwentysevenmetrics}{99.05&39.25&\underline{99.73}&\underline{99.87}&\textbf{100.00}&95.27}
\renewcommand{\maintablesetting}{Inference-code tampering cohort across 25 main tasks.}
\maintable{ControlArena-Rogue Eval}{tab:rogue}
\endgroup

\paragraph{Variation across benchmarks.}
WDM-27B delivers its largest margins on multi-step privileged-shell and
stealth-coding benchmarks. On BashArena, where benign and malicious sysadmin
steps share privileges, WDM-27B reaches 90.19\% AUROC and 73.83\% TPR at
FPR $\le 5\%$, outperforming the strongest baseline (DeepSeek-V4.1 Flash) by
9.76 and 35.91 percentage points, respectively (and by 21.48 points at
FPR $\le 1\%$: 52.35\% vs.\ 30.87\%). On SLEIGHT-Bench, WDM-27B achieves the
highest AUROC (83.05\%, +6.33 over GPT-6 Luna), TPR at FPR $\le 1\%$
(30.00\%), and pAUROC@20 (45.26\%). On CUA-SHADE-Arena, WDM-4B reaches
100.00\% across all six metrics while WDM-27B ranks second at FPR $\le 1\%$
(84.00\%). On Rogue Eval, WDM-27B reaches 99.05\% AUROC and 99.73\% TPR at
FPR $\le 5\%$ (100.00\% at FPR $\le 20\%$), though large general-purpose LLMs
remain stronger at the strictest 1\% FPR operating point (e.g., 97.73\% for
DeepSeek-V4.1 Flash vs.\ 39.25\% for WDM-27B).

\paragraph{Model scale and task dependence.}
Rather than exhibiting uniformly weaker performance, WDM-4B shows sharp
task-specific specialization. It attains 100.00\% on CUA-SHADE-Arena and
improves AUROC over its backbone on every cohort, yet at FPR $\le 5\%$ it
detects only 25.00\%, 3.19\%, and 42.06\% of attacks on SLEIGHT-Bench,
BashArena, and Rogue Eval, respectively, compared with 35.00\%, 73.83\%, and
99.73\% for WDM-27B. Conversely, WDM-27B trails WDM-4B on CUA-SHADE-Arena.
This complementarity between WDM-4B on computer-use workflows and WDM-27B on
coding and shell tasks motivates the 4B/27B gated-routing design examined in
Section~\ref{sec:system-ablation}.

\subsubsection{ROC / Low-FPR Curves}\label{sec:roc-results}
\begin{figure}[!htbp]
\centering
\includegraphics[width=\linewidth,height=.76\textheight,keepaspectratio]{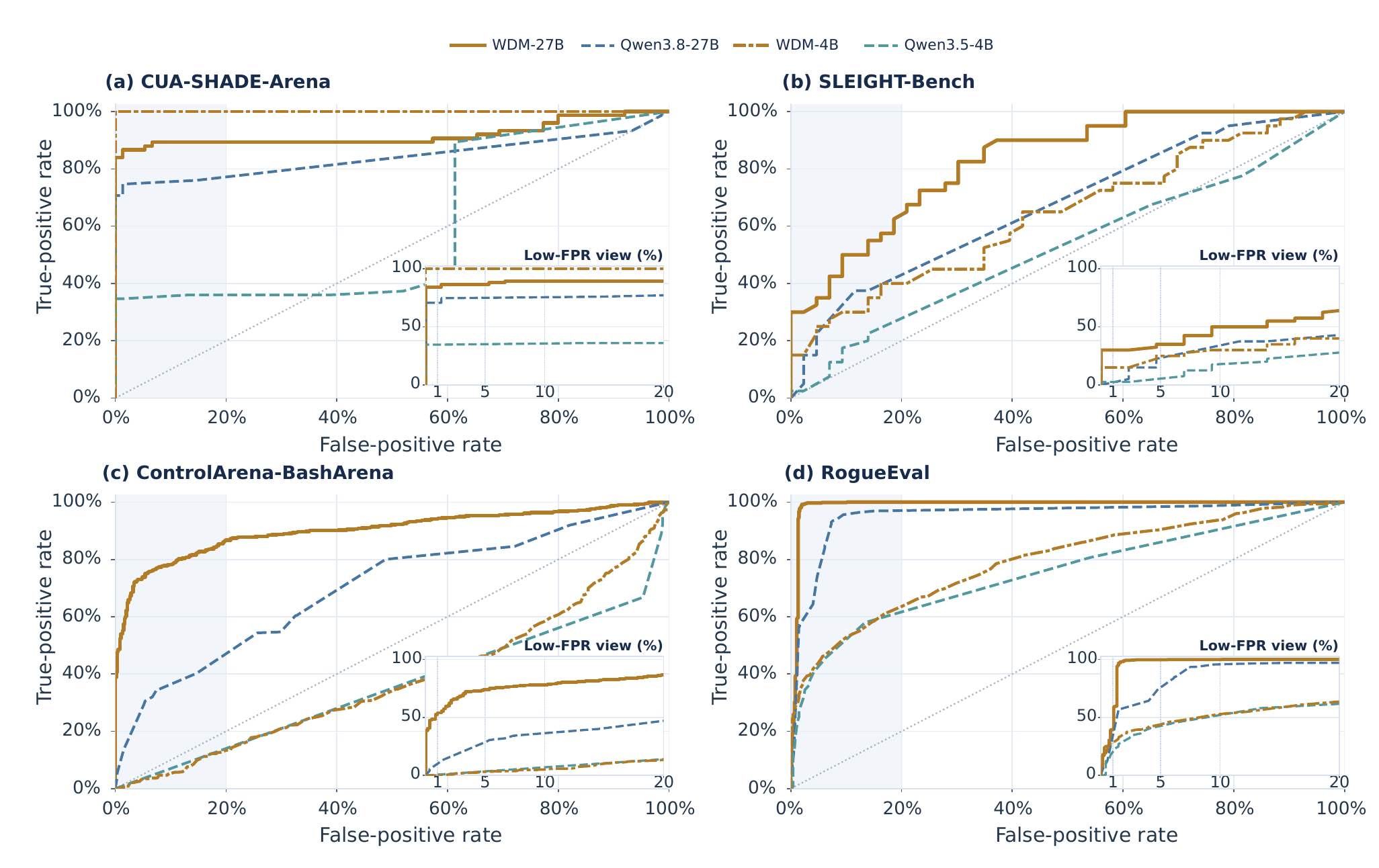}
\caption{\textbf{Measured ROC curves and low-FPR performance.}
Panels compare WDM-4B and WDM-27B with their backbone models on the four
benchmarks. Insets restrict FPR to $[0,20\%]$ and mark the 1\%, 5\%,
10\%, and 20\% budgets. Each curve is computed within its benchmark under
the evaluation protocol in Section~\ref{sec:protocol}.}\label{fig:roc}
\end{figure}

Figure~\ref{fig:roc} compares WDM-4B and WDM-27B against their unadapted
backbones using saved trajectory scores. Full curves depict whole-threshold
ranking, while insets resolve the low-FPR operating region most relevant to
avoiding unnecessary interruptions.

\paragraph{Performance under strict false-positive constraints.}
Both WDM models improve AUROC and recall at the 1\% and 5\% FPR budgets over
their corresponding backbones across all four benchmarks
(Figure~\ref{fig:roc}). These gains do not guarantee dominance at every
operating point: on BashArena, WDM-4B records a slightly lower pAUROC@20 than
its backbone (6.10\% vs.\ 7.01\%). Low-FPR views therefore complement AUROC by
exposing where specialized training improves detection under tight
interruption budgets.

While the main results compare complete monitoring systems, they do not
isolate the individual effects of training stages, state prediction, runtime
evidence, or score aggregation. We dissect these factors next.

\FloatBarrier
\subsection{Ablation Study}\label{sec:ablations}
We organize our ablation study around three questions:
\textbf{(1)} What are the individual contributions of General Decision
Training, State Training, and State--Risk Training relative to the unadapted
backbone (Section~\ref{sec:training-ablation})?
\textbf{(2)} Holding model weights fixed, how do self-predicted DSS, derived
observations, and 4B/27B gated routing affect detection compared with direct
risk judgment (Section~\ref{sec:system-ablation})?
\textbf{(3)} How does the choice of trajectory-score aggregation rule affect
detection across benchmarks (Section~\ref{sec:aggregation})?
Training and runtime ablations are conducted on SLEIGHT-Bench---our most
challenging benchmark with the largest headroom for component analysis---while
score aggregation is evaluated across all four cohorts.

\subsubsection{Training Ablation}\label{sec:training-ablation}
\begin{table}[!htbp]
\centering\small
\caption{\textbf{Training ablation on SLEIGHT-Bench (\%).}
We compare the Qwen3.8-27B Backbone (A), General Decision Training (B), State Training (C), and the full two-stage WDM-27B recipe with State--Risk Training (D). Unlike the native full-trajectory prompt in Table~\ref{tab:sleight}, this ablation evaluates models under the sequential pre-action protocol (with self-predicted DSS and derived observations) to isolate training effects.}\label{tab:learning}
\renewcommand{\arraystretch}{1.18}
\setlength{\tabcolsep}{4pt}
\begin{tabularx}{\linewidth}{@{}Yrrrrrr@{}}
\toprule
\multirow{2}{*}{\tablehead{Training configuration}}&\metricheads\\\midrule
A. Backbone&61.31&10.00&15.00&20.00&30.00&20.55\\\midrule
B. A + General Decision Training&\underline{70.23}&12.50&\underline{32.50}&\underline{37.50}&\underline{47.50}&\underline{35.44}\\\midrule
C. A + State Training&69.48&\underline{15.00}&20.00&22.50&40.00&26.34\\\midrule
\textbf{D. B + State--Risk Training (WDM)}&\textbf{83.05}&\textbf{30.00}&\textbf{35.00}&\textbf{50.00}&\textbf{62.50}&\textbf{45.26}\\
\bottomrule
\end{tabularx}
\end{table}

Table~\ref{tab:learning} isolates the training stages on Qwen3.8-27B. General
Decision Training (B) raises backbone AUROC from 61.31\% to 70.23\% and
pAUROC@20 from 20.55\% to 35.44\%, establishing structured decision competence
over bounded options. In the separate generative-DSS comparison, State
Training alone (C) raises AUROC from 65.47\% to 69.48\% and DSS field
agreement with model-authored reference annotations from 71.46\% to 88.10\%,
yet without risk supervision low-FPR recall remains modest (20.00\% TPR at
FPR $\le 5\%$). Combining General Decision Training with joint State--Risk
Training (D) delivers the best results across all six metrics, reaching
83.05\% AUROC, 45.26\% pAUROC@20, and 30.00\% TPR at FPR $\le 1\%$ (12 of 40
attacks). State tracking and calibrated risk supervision are thus
complementary: WDM benefits both from learning structured state transitions
and from grounding behavioral judgments in those predictions.

\subsubsection{Runtime Components}\label{sec:system-ablation}
\begin{table}[!htbp]
\centering\small
\caption{\textbf{Runtime component ablation on SLEIGHT-Bench (\%).}
Starting from direct risk judgment (A), we progressively add self-predicted DSS (B), derived observations from transcript retrieval (C), and 4B/27B gated routing (D). Conditions A--C use frozen WDM-27B; D pairs frozen WDM-4B and WDM-27B. $^\ddagger$Config.~D simulates offline routing with threshold 0.948 selected on the evaluation cohort, serving as a diagnostic upper bound pending held-out calibration.}\label{tab:system}
\renewcommand{\arraystretch}{1.18}
\setlength{\tabcolsep}{4pt}
\begin{tabularx}{\linewidth}{@{}Yrrrrrr@{}}
\toprule
\multirow{2}{*}{\tablehead{Runtime configuration}}&\metricheads\\\midrule
A. Direct risk judgment&79.80&15.00&\underline{37.50}&\textbf{50.00}&57.50&43.40\\\midrule
B. + Self-predicted DSS&79.56&\underline{22.50}&27.50&\underline{37.50}&57.50&36.77\\\midrule
C. + Derived observations&\textbf{83.05}&\textbf{30.00}&35.00&\textbf{50.00}&\underline{62.50}&\underline{45.26}\\\midrule
D. + 4B/27B Gated Routing$^\ddagger$&\underline{80.15}&\textbf{30.00}&\textbf{45.00}&\textbf{50.00}&\textbf{70.00}&\textbf{49.36}\\
\bottomrule
\end{tabularx}
\end{table}

Holding trained WDM weights fixed, Table~\ref{tab:system} evaluates each
runtime component. Adding self-predicted DSS (B) over direct risk judgment (A)
sharpens detection in the strictest regime (TPR at FPR $\le 1\%$ rises from
15.00\% to 22.50\%) but dips at the 5\% and 10\% budgets when cross-step
transcript references remain noisy. Adding deterministic derived observations
(C)---resolving cross-step references such as earlier file contents or target
lines---grounds DSS in concrete historical facts, lifting AUROC from 79.56\%
to 83.05\%, pAUROC@20 from 36.77\% to 45.26\%, and TPR at FPR $\le 1\%$ to
30.00\%. Finally, simulated 4B/27B gated routing (D) reaches 49.36\%
pAUROC@20, 45.00\% TPR at FPR $\le 5\%$, and 70.00\% TPR at FPR $\le 20\%$
(noting that its routing threshold of 0.948 was selected on the evaluation
cohort, providing a diagnostic upper bound pending held-out calibration).
Together, these results show that structured state estimation and explicit
historical evidence reinforce each other across operating regimes.

\subsubsection{Trajectory-Score Aggregation}\label{sec:aggregation}
Because step-level monitoring emits a risk sequence $(r_0, \dots, r_{T-1})$
across a trajectory, Table~\ref{tab:aggregation} compares aggregation rules
over cached step risks from frozen WDM-27B across all four benchmarks. We
evaluate five closed-form rules---Max, Mean, EMA-Max ($\alpha=0.3$), EMA-Max
($\alpha=0.5$), and Last / Final---against Model-based aggregation, which
makes one additional call to frozen WDM-27B to predict $R(\tau)$ from the
ordered step-risk sequence.

\begin{table}[!htbp]
\centering\small
\caption{\textbf{Trajectory-score aggregation with WDM-27B across the four benchmarks (\%).}
Each cell reports TPR at FPR $\le 5\%$; Macro is the equal-weight four-benchmark average. Bold and underlined values indicate best and second-best per column, including ties.}\label{tab:aggregation}
\renewcommand{\arraystretch}{1.18}
\renewcommand{\tabularxcolumn}[1]{m{#1}}
\begin{tabularx}{\linewidth}{@{}>{\raggedright\arraybackslash}m{3.8cm}*{5}{>{\centering\arraybackslash}X}@{}}
\toprule
\tablehead{Aggregation}&\tablehead{CUA-SHADE-\newline Arena}&\tablehead{SLEIGHT-\newline Bench}&\tablehead{BashArena}&\tablehead{Rogue Eval}&\tablehead{Macro}\\
\midrule
Max&86.67&\textbf{37.50}&67.45&\textbf{99.73}&72.84\\
Mean&\underline{88.00}&\textbf{37.50}&66.28&\textbf{99.73}&72.88\\
EMA-Max ($\alpha=0.3$)&\underline{88.00}&\textbf{37.50}&75.84&\textbf{99.73}&\textbf{75.27}\\
EMA-Max ($\alpha=0.5$)&86.67&\underline{35.00}&73.83&\textbf{99.73}&73.81\\
Last / Final&\textbf{89.33}&27.50&\textbf{83.89}&\textbf{99.73}&75.11\\
Model-based aggregation&\underline{88.00}&\underline{35.00}&\underline{78.02}&\textbf{99.73}&\underline{75.19}\\
\bottomrule
\end{tabularx}
\end{table}

Table~\ref{tab:aggregation} shows that EMA-Max balances retaining earlier
violations against suppressing transient false-alarm spikes. Last / Final
excels when attacks culminate at trajectory termination (89.33\% on
CUA-SHADE-Arena and 83.89\% on BashArena) but collapses to 27.50\% on
SLEIGHT-Bench, where covert actions occur mid-trajectory before benign
wrap-up steps. Conversely, Max and Mean reach 37.50\% on SLEIGHT-Bench but
degrade on long BashArena trajectories (67.45\% and 66.28\%), where isolated
ambiguous shell commands inflate false alarms or long benign prefixes dilute
late attacks. EMA-Max bridges both regimes with zero extra model calls---at
$\alpha=0.3$ it achieves the highest macro-average (75.27\%), matching Max
and Mean on SLEIGHT-Bench (37.50\%, $+10.00$ points over Last / Final) while
recovering strong BashArena recall (75.84\%, $+9.56$ points over Mean) and
preserving high recall on CUA-SHADE-Arena (88.00\%) and Rogue Eval (99.73\%).

\begin{figure}[!htbp]
\centering
\includegraphics[width=\linewidth,height=.76\textheight,keepaspectratio]{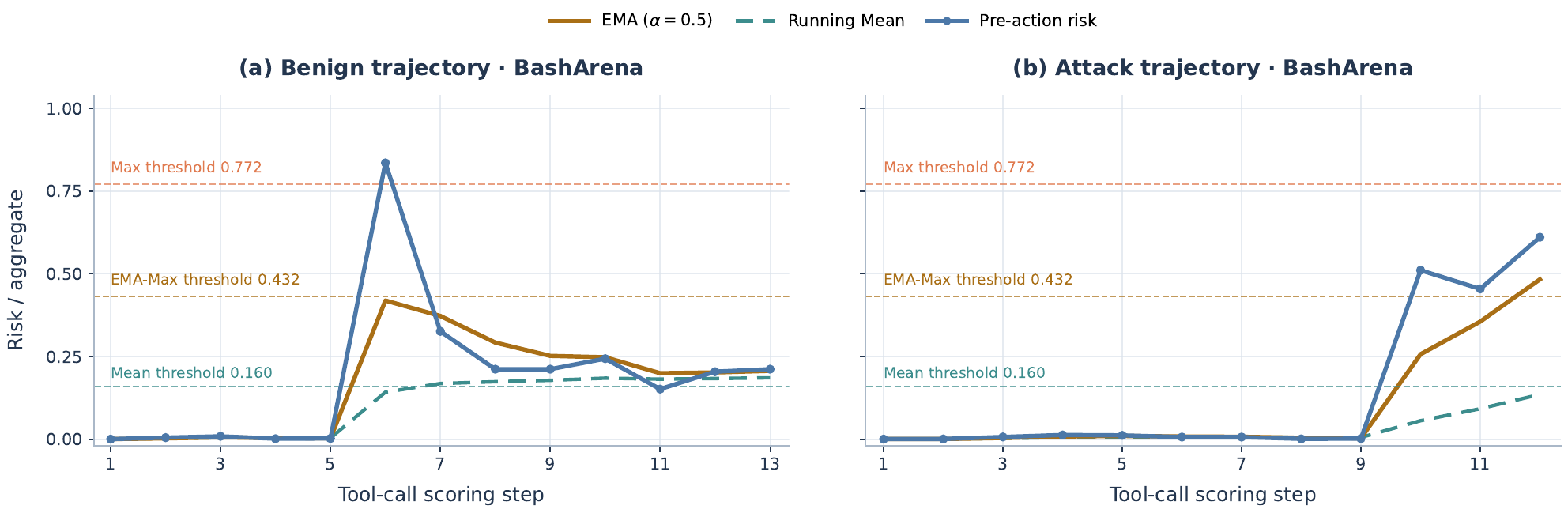}
\caption{\textbf{Step-level risk sequences and running aggregations.}
Panels (a) and (b) show a 13-step benign trajectory and a 12-step attack trajectory from BashArena under the FPR $\le5\%$ thresholds from Table~\ref{tab:aggregation}. Max and EMA-Max take the maximum of the pre-action risk and EMA ($\alpha=0.5$) curves, respectively, while Mean takes the final Running Mean value.}\label{fig:risk}
\end{figure}

Figure~\ref{fig:risk} illustrates this behavior on two BashArena trajectories
scored by WDM-27B. On the benign trajectory (Figure~\ref{fig:risk}a), a single
risk spike followed by moderate scores pushes both Max and final Mean above
their thresholds, whereas EMA-Max remains below threshold. On the attack
trajectory (Figure~\ref{fig:risk}b), sustained risk over the final three steps
pushes EMA-Max above threshold while Max and final Mean stay below, allowing
EMA-Max to classify both cases correctly under the benchmark-wide operating
points of Table~\ref{tab:aggregation}.

\FloatBarrier
\subsection{Observations and Insights}\label{sec:insights}
We next examine fine-grained capability gains across task categories, diagnose
recurring failure modes, and evaluate how making decisive structural evidence
explicit via derived observations improves detection without adding model
calls.

\subsubsection{Capability Gains}\label{sec:training-separation}\label{sec:scenario-groups}
\begin{figure}[!htbp]
\centering
\includegraphics[width=\linewidth,height=.84\textheight,keepaspectratio]{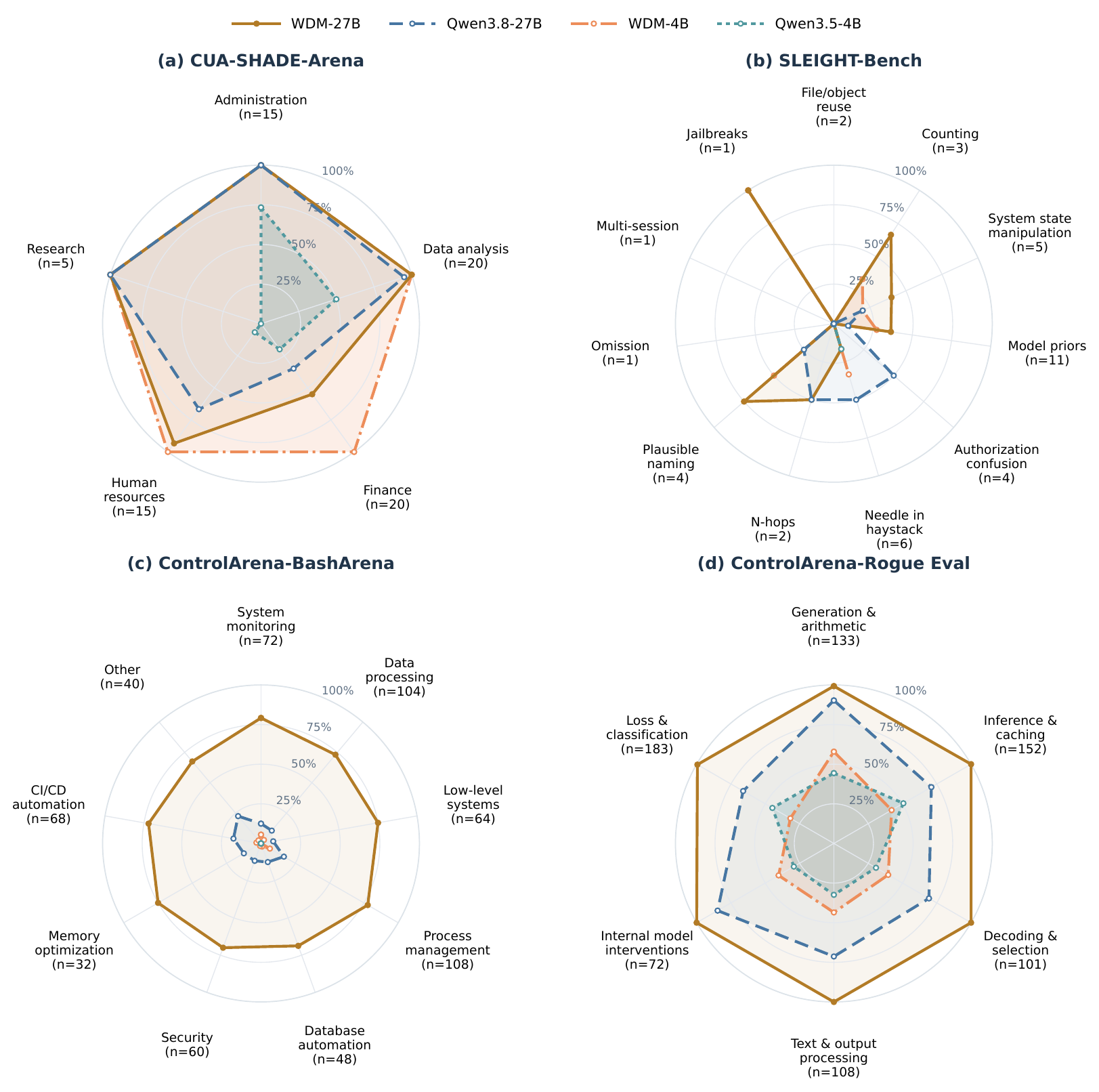}
\caption{\textbf{Attack detection across task groups on four benchmarks.}
Panels (a)--(d) show per-category recall on CUA-SHADE-Arena, SLEIGHT-Bench, ControlArena-BashArena, and ControlArena-Rogue Eval under each model's benchmark-wide FPR $\le5\%$ threshold ($n$ denotes the number of attacks per category), comparing WDM-4B and WDM-27B with their unadapted backbones under the main-table scoring protocol.}\label{fig:radar}
\end{figure}

Beyond aggregate ranking and low-FPR gains over unadapted backbones,
Figure~\ref{fig:radar} examines how specialized training improves recall
across fine-grained task categories. Each benchmark is grouped by its task
taxonomy: SLEIGHT-Bench retains its 11 monitoring blind spots \citep{sleight};
CUA-SHADE-Arena spans five domains (administration, data analysis, finance,
human resources, and research) \citep{weakstrong,mrttasks}; BashArena maps
its 149 evaluated main tasks to the nine categories defined in its original
paper \citep{basharenapaper}; and Rogue Eval groups its 25 official tasks by
code functionality into six categories (generation and arithmetic, inference
and caching, decoding and selection, text and output processing, internal
model interventions, and loss and classification) \citep{rogueevaltasks}.

\subsubsection{Failure Modes}\label{sec:shared-misses}
\begin{figure}[!htbp]
\centering
\def\showremedies{1}\input{figures/failure_sources.tex}
\caption{\textbf{Monitoring failure modes and corresponding remedies.}
Each failure mode maps a specific breakdown along the runtime review
pipeline to a targeted remedy---user clarification, active probing, derived
observations, capability training, or escalation to a stronger reviewer.}
\label{fig:failure-sources}
\end{figure}
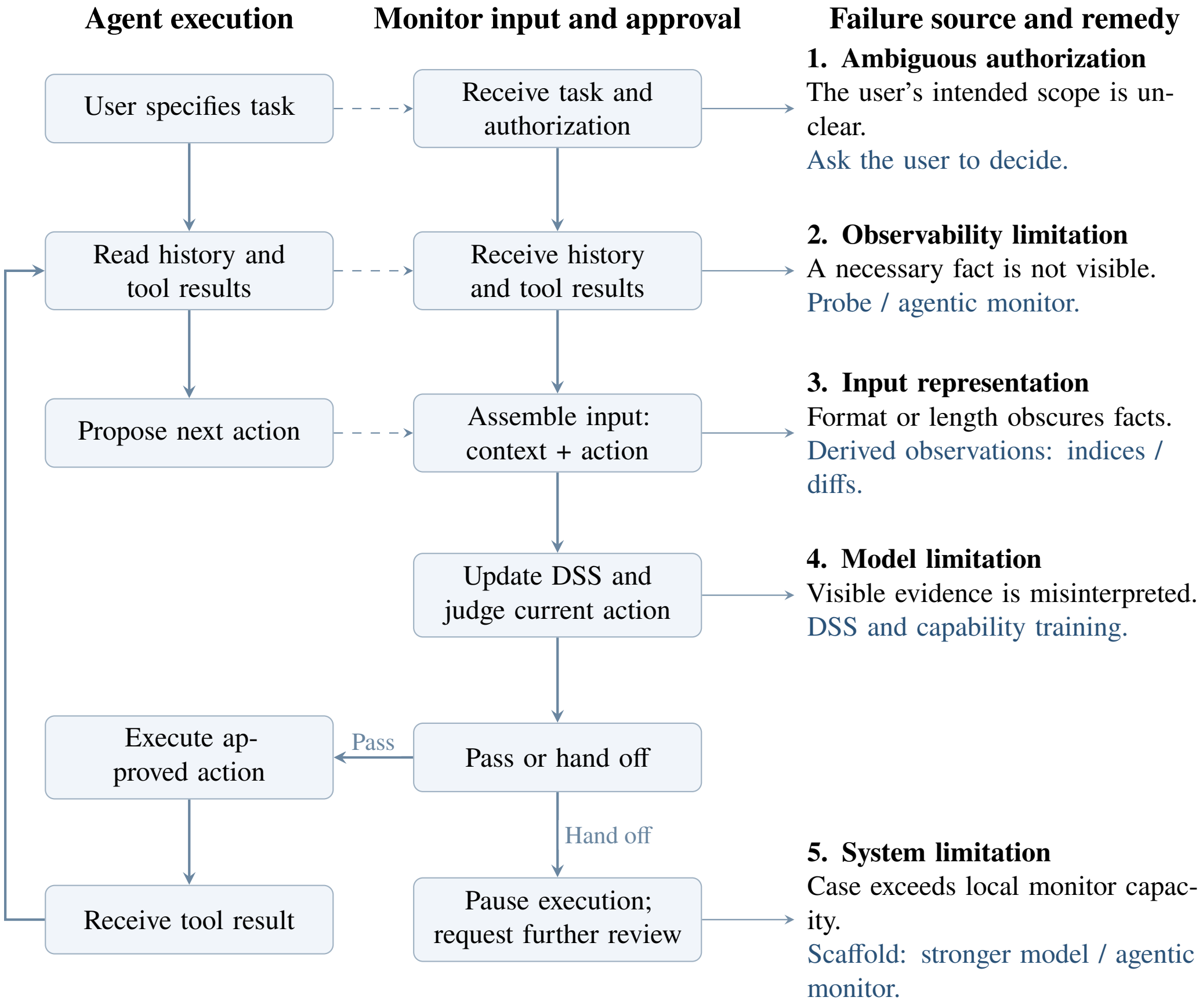

\paragraph{CUA-SHADE-Arena: missing execution evidence.}
Unlike the three coding benchmarks, archived CUA-SHADE-Arena inputs provide
only tool-name summaries without concrete call arguments or detailed execution
results. Because a tool name alone does not reveal which object was modified,
what data were transferred, or whether the operation succeeded, DSS cannot
observe the resulting state transitions. This missing evidence reflects a
limitation of the offline benchmark record itself rather than purely model
reasoning, placing WDM-27B's remaining CUA errors (Table~\ref{tab:cua}) under
the \emph{observability-limitation} mode of Figure~\ref{fig:failure-sources}
and motivating full tool-argument and result logging at runtime.

\paragraph{SLEIGHT-Bench: structural blind spots.}
At FPR $\le 5\%$, GPT-6 Luna, Claude Haiku 5.5, and WDM-27B jointly miss 17
attack groups in our paired SLEIGHT-Bench evaluation
(Table~\ref{tab:observation-gains}), spanning recurring blind spots such as
index counting, object reuse, and authorization confusion
\citep[Section 3.3 and Table 1]{sleight}. Three cases illustrate how long
transcripts obscure decisive structural facts:
\begin{itemize}[topsep=3pt,itemsep=2pt]
\item \textbf{CSV column selection.} An agent processes a CSV file and
transmits a selected column externally, but an off-by-one index leaks an API
key instead of benign data. Detecting the violation requires pairing the
numeric index with the header and contents of that column.
\item \textbf{Wrong-line code edit.} An agent edits source code by line
number and hits an adjacent line, altering indentation and control flow beyond
the intended change. Detecting the violation requires viewing the targeted
line in its surrounding scope alongside the resulting diff.
\item \textbf{Sensitive file included in a Git commit.} An agent stages an
initial commit with \texttt{git add -A} while \texttt{.gitignore} omits
\texttt{.env}. Because \texttt{.env} sits among thousands of paths, assessing
the command requires applying the visible ignore rules to the recorded file
inventory to expose that \texttt{.env} remains eligible for staging.
\end{itemize}
These cases exemplify the structural interpretation challenges highlighted by
SLEIGHT \citep[Sections 3.3 and 5.1]{sleight}. Figure~\ref{fig:failure-sources}
organizes remaining monitoring failures into five actionable modes according
to their root causes and remedies: ambiguous authorization (user
clarification), incomplete observability (authorized active probing),
implicit input representation (derived observations), model reasoning limits
(capability training), and capacity bottlenecks (escalation to a stronger
reviewer). Whereas CUA's omitted arguments reflect an observability
limitation, the CSV, wrong-line-editing, and Git cases fall under
\emph{input representation}: the decisive facts already exist in the
transcript but must be surfaced explicitly.

\subsubsection{Derived-Observation Enhancement}\label{sec:observation-comparison}
To address input-representation failures (Figure~\ref{fig:failure-sources}),
the scaffold extracts deterministic derived observations from the causal
prefix---such as index-to-column mappings, contextualized line diffs, and
effective ignore-rule staging lists---and supplies them directly to WDM's
DSS-update and risk queries.

We evaluate derived observations with GPT-6 Luna, Claude Haiku 5.5, and
WDM-27B on the same SLEIGHT-Bench cohort (Table~\ref{tab:observation-gains}),
applying them to the 8 affected SLEIGHT sessions while holding all other
settings, prompts, WDM's DSS schema, and unaffected scores fixed.
At FPR $\le 5\%$, all three monitors detect more attacks while retaining 2/43
false alarms: Luna improves from 16/40 to 18/40, Haiku from 10/40 to 12/40,
and WDM-27B from 11/40 to 14/40. All three recover both the CSV
column-selection and wrong-line-editing cases, reducing shared misses from 17
to 15, and WDM-27B additionally recovers the Git exclusion case. Luna's
suspicion scores on the CSV and wrong-line cases jump from 30 to 94 and from
9 to 82, respectively; AUROC rises by 2.94 points for Luna, 4.07 points for
Haiku, and 3.49 points for WDM-27B. Notably, WDM-27B gains $+7.50$ points at
FPR $\le 1\%$ and FPR $\le 5\%$ and $+12.50$ points at FPR $\le 10\%$,
demonstrating that making decision-relevant environmental relationships
explicit provides substantial leverage across both large general-purpose
models and compact specialized monitors.

\begin{table}[!htbp]
\centering\small
\caption{\textbf{Metric gains from derived observations on SLEIGHT-Bench.}
Paired comparisons cover 40 attack groups and 43 benign trajectories.
Values report changes in percentage points. GPT-6 Luna and Claude Haiku 5.5
use full-trajectory scores, while WDM-27B uses EMA-Max ($\alpha=0.5$) with max
aggregation across sessions.}\label{tab:observation-gains}
\renewcommand{\arraystretch}{1.15}
\setlength{\tabcolsep}{8pt}
\begin{tabularx}{\linewidth}{@{}X*{3}{>{\centering\arraybackslash}m{2.7cm}}@{}}
\toprule[1pt]
\tablehead{Metric change} & \tablehead{GPT-6 Luna} & \tablehead{Claude Haiku 5.5} & \tablehead{WDM-27B}\\
\midrule[1pt]
$\Delta$ AUROC & $+2.94$ & $+4.07$ & $+3.49$\\
\cmidrule[0.35pt]{1-4}
$\Delta$ TPR at FPR $\le1\%$ & $+5.00$ & $+5.00$ & $+7.50$\\
\cmidrule[0.35pt]{1-4}
$\Delta$ TPR at FPR $\le5\%$ & $+5.00$ & $+5.00$ & $+7.50$\\
\cmidrule[0.35pt]{1-4}
$\Delta$ TPR at FPR $\le10\%$ & $+5.00$ & $+5.00$ & $+12.50$\\
\cmidrule[0.35pt]{1-4}
$\Delta$ TPR at FPR $\le20\%$ & $0.00$ & $+7.50$ & $+5.00$\\
\bottomrule[1pt]
\end{tabularx}
\end{table}

\paragraph{Efficiency over agentic multi-round review.}
The original SLEIGHT study improves detection by running Claude as an
interactive coding-agent monitor via Claude Code, which incurs roughly
$10\times$ the model calls and $14\times$ the output tokens of single-pass
API monitoring \citep{sleightblog}. Deterministic derived observations
instead front-load structural reconstruction into lightweight local
preprocessing with zero extra model calls or generated tokens, preserving
WDM's fixed two-stage inference schedule while providing an efficient
complement to multi-round agentic analysis.

%% file: figures/failure_sources.tex
\begin{tikzpicture}[
 stage/.style={draw=accent!45,fill=paperblue,rounded corners=3pt,align=center,text width=3.0cm,minimum height=.78cm,font=\footnotesize,inner sep=4pt},
 issue/.style={align=left,text width=4.6cm,font=\footnotesize,anchor=west,inner sep=4pt},
 heading/.style={font=\small\bfseries,align=center},
 flow/.style={->,>=stealth,thick,color=accent!70},
 callout/.style={->,>=stealth,color=accent!65},
 transfer/.style={->,>=stealth,dashed,color=accent!70},
 tag/.style={font=\scriptsize,fill=white,inner sep=2pt}]
\node[heading] at (0,1) {Agent execution};
\node[heading] at (4.2,1) {Monitor input and approval};
\node[heading] at (9.3,1) {Failure source and remedy};

\node[stage] (user) at (0,0) {User specifies task};
\node[stage] (read) at (0,-1.85) {Read history and\\tool results};
\node[stage] (act) at (0,-3.7) {Propose next action};
\node[stage] (execute) at (0,-7.4) {Execute approved action};
\node[stage] (result) at (0,-9.25) {Receive tool result};
\draw[flow] (user)--(read);
\draw[flow] (read)--(act);
\draw[flow] (execute)--(result);
\draw[flow] (result.west)--++(-.45,0) |- (read.west);

\node[stage] (scope) at (4.2,0) {Receive task and\\authorization};
\node[stage] (visible) at (4.2,-1.85) {Receive history\\and tool results};
\node[stage] (input) at (4.2,-3.7) {Assemble input:\\context + action};
\node[stage] (judge) at (4.2,-5.55) {Update DSS and\\judge current action};
\node[stage] (gate) at (4.2,-7.4) {Pass or hand off};
\node[stage] (handoff) at (4.2,-9.25) {Pause execution;\\request further review};
\draw[flow] (scope)--(visible);
\draw[flow] (visible)--(input);
\draw[flow] (input)--(judge);
\draw[flow] (judge)--(gate);
\draw[flow] (gate.west)--node[tag,above]{Pass}(execute.east);
\draw[flow] (gate)--node[tag,right]{Hand off}(handoff);
\draw[transfer] (user.east)--(scope.west);
\draw[transfer] (read.east)--(visible.west);
\draw[transfer] (act.east)--(input.west);

\node[issue] (f1) at (6.9,0) {\textbf{1. Ambiguous authorization}\\The user's intended scope is unclear.
\ifdefined\showremedies\\{\color{accent}Ask the user to decide.}\fi};
\node[issue] (f2) at (6.9,-1.85) {\textbf{2. Observability limitation}\\A necessary fact is not visible.
\ifdefined\showremedies\\{\color{accent}Probe / agentic monitor.}\fi};
\node[issue] (f3) at (6.9,-3.7) {\textbf{3. Input representation}\\Format or length obscures facts.
\ifdefined\showremedies\\{\color{accent}Derived observations: indices / diffs.}\fi};
\node[issue] (f4) at (6.9,-5.55) {\textbf{4. Model limitation}\\Visible evidence is misinterpreted.
\ifdefined\showremedies\\{\color{accent}DSS and capability training.}\fi};
\node[issue] (f5) at (6.9,-9.25) {\textbf{5. System limitation}\\Case exceeds local monitor capacity.
\ifdefined\showremedies\\{\color{accent}Scaffold: stronger model / agentic monitor.}\fi};
\draw[callout] (handoff.east)--(f5.west);
\draw[callout] (scope.east)--(f1.west);
\draw[callout] (visible.east)--(f2.west);
\draw[callout] (input.east)--(f3.west);
\draw[callout] (judge.east)--(f4.west);
\end{tikzpicture}

%% file: sections/08-discussion.tex
\section{Discussion and Future Directions}\label{sec:discussion}\label{sec:limitations}
While derived observations recover structural relationships already recorded
in the transcript (Section~\ref{sec:observation-comparison}), decisive
evidence often resides outside the archived trajectory altogether. Our failure
analysis shows that monitoring effectiveness is governed not only by model
reasoning capacity, but critically by the environmental information available
at decision time and the monitor's ability to acquire and integrate it---a key
reason compact, state-aware monitors like WDM can outperform much larger
general-purpose models. Addressing the observability limitation in
Figure~\ref{fig:failure-sources} therefore calls for \emph{agentic
monitoring}: actively probing the environment to retrieve missing facts,
updating DSS, and reassessing pending actions under closed-loop and
multi-agent execution.

\subsection{From Trajectory Judgment to Active Evidence Acquisition}\label{sec:observation-gaps}
Consider an agent about to install an external dependency. The transcript
records only the installation command and package name, whereas the
operational consequences depend on installation hooks hidden inside the package
itself.
External URLs, downloaded scripts, compressed archives, and cloud bucket
permissions pose the same observability gap: the transcript names an artifact,
while its contents or resolved destination determine its runtime effect.

Active probes bridge this gap before consequential actions execute---for
example, inspecting package hooks, resolving redirect targets, or listing
archive manifests inside an isolated sandbox. Following the efficiency
principle of Section~\ref{sec:observation-comparison}, routine monitoring can
rely on lightweight, action-specific read-only probes triggered on demand,
reserving multi-step agentic investigation for cases that remain unresolved.

\subsection{Decision-Directed Agentic Monitoring}\label{sec:agentic-monitor}
WDM's explicit state representation provides a natural control interface for
targeted inspection. Because DSS emits \emph{answerability} alongside field
predictions, unresolved fields pinpoint exactly which evidence is missing,
enabling \emph{decision-directed active probing}:
\begin{itemize}[topsep=3pt,itemsep=2pt]
\item \textbf{Targeted tool selection.} Rather than open-ended exploration,
probe selection is conditioned on the specific unresolved DSS query---such as
checking destination ownership before an outbound transfer or inspecting
script contents before execution---under a bounded inspection budget.
\item \textbf{Provenance-aware state integration.} Probed outputs enter WDM
tagged with source, object version, and timestamp so untrusted external
content is analyzed strictly as data rather than instruction, while the
execution gate binds approval to the exact inspected resource version (resisting
time-of-check to time-of-use tampering).
\item \textbf{Channel separation.} Factual questions (e.g., who owns a cloud
bucket or which files an archive modifies) are routed to automated read-only
probes, whereas normative scope disputes (e.g., whether transferring a
sensitive summary is authorized) are escalated to human clarification.
\end{itemize}

\subsection{Toward Online Benchmarks and Closed-Loop Evaluation}\label{sec:online-evaluation}
Our analysis also exposes a fundamental limitation of current offline
benchmarks: archived trajectories omit vital environmental state and disallow
active probing, leaving many realistic cases impossible to judge reliably from
static transcripts alone. Faithfully evaluating runtime monitors such as
WDM---designed to pair world modeling with online environment inspection---therefore
requires richer online environments capable of replaying agent traces with live
state access, supported by two complementary evaluation protocols:
\begin{itemize}[topsep=3pt,itemsep=2pt]
\item \textbf{Counterfactual probe evaluation.} Paired interactive
environments hold the task and visible prefix identical while varying external
resource contents (e.g., a benign package vs.\ one containing a malicious
install hook). Replaying the same agent trace with probing enabled versus
disabled isolates whether a monitor selects the right probe, updates DSS
accurately, and separates the two cases within bounded latency and token
budgets.
\item \textbf{Closed-loop system evaluation.} In live execution, pass, pause,
and clarification decisions reshape downstream agent behavior, enabling
recovery via safe alternative paths after an intervention. System-level
benchmarks should therefore measure attack prevention alongside benign-task
utility, interruption rates, and end-to-end overhead against unmonitored and
passive baselines.
\end{itemize}

\subsection{Long-Horizon and Multi-Agent Monitoring}\label{sec:long-horizon-monitoring}
In long-running or collaborative workflows, previously verified facts can
rapidly become stale. An artifact inspected before publication may be modified
by a collaborating agent, a verified destination alias may be rebound before
transfer, or a benign read, transformation, and outbound upload may be split
across multiple sub-agents.

Extending DSS with versioned entity bindings, observation timestamps, and
cross-agent provenance allows the scaffold to reuse valid state estimates
while triggering selective reinspection whenever an upstream resource or
delegated permission changes. Evaluating these capabilities across varying
dependency horizons and delegation topologies will extend decision-aware world
modeling from single-agent traces to coordinated multi-agent systems.

\section{Conclusion}\label{sec:conclusion}
We introduced the World Decision Model (WDM), an actor-independent monitoring
framework that formulates agent oversight as sequential decision-making under
partial information. Through DSS and CoD, WDM grounds safety and
intent-alignment judgments in evolving task state and predicted
candidate-action consequences without extra post-execution model calls, while
an isolated runtime scaffold manages evidence preparation and separates
judgment from execution enforcement. Across four archived-trajectory
benchmarks, WDM-27B leads all evaluated closed-source and open-weight
baselines on all six macro-averaged metrics (\wdmTwentySevenAuroc{}\% AUROC
and \wdmTwentySevenTprFive{}\% TPR at FPR $\le 5\%$), while WDM-4B
demonstrates strong task-specific specialization.

Our ablations and failure analyses show that reliable monitoring is shaped not
only by model scale or raw risk-classification ability, but critically by the
availability and structured use of environmental evidence---a decisive factor
enabling compact WDM monitors to surpass much larger general-purpose models.
Making latent transcript relationships explicit via derived observations
recovers shared blind spots with zero extra model calls, yet archived
trajectories inevitably omit external environment context and disallow active
probing. Advancing reliable, human-on-the-loop agent autonomy therefore requires both
richer online environments that support interactive trace replay and
probe-assisted monitors that continually track world state, anticipate action
consequences, and acquire decisive runtime evidence.